\documentclass[11pt,a4paper]{article}
\usepackage{arxiv}
\usepackage{iftex}
\ifPDFTeX
  \usepackage{cmap}
\fi
\usepackage[utf8]{inputenc}
\usepackage[T1]{fontenc}
\usepackage{lmodern}
\usepackage{amsmath,amssymb,amsthm}
\usepackage{booktabs}
\usepackage{array}
\usepackage{tabularx}
\newcolumntype{Y}{>{\raggedright\arraybackslash}X}
\newcolumntype{L}[1]{>{\raggedright\arraybackslash}p{#1}}
\usepackage{graphicx}
\usepackage{placeins}
\usepackage{hyperref}
\usepackage{xcolor}
\usepackage{microtype}

\newtheorem{theorem}{Theorem}
\newtheorem{proposition}{Proposition}

\newtheorem{definition}{Definition}

\title{DTBrain: A Five-Hemisphere, Five-Faculty Cognitive Substrate, Multi-Faculty Derivation, and Self-Model Architecture for Sovereign Digital Twins}
\shorttitle{DTBrain: Five-Hemisphere, Five-Faculty Cognitive Substrate}

\author{
  Kudakwashe Dube, PhD \\
  Eidolon AI, Kupa Holdings Ltd, United Kingdom \\
  \texttt{kuda@eidolonai.co.uk}
}

\begin{document}
\maketitle

\begin{abstract}
Digital Twins (DTs) are observation-rooted virtual counterparts of human and non-human entities, from machinery and smart homes to people, requiring lifelong reasoning under privacy and legal bounds. The core problem is unifying causal inference, statutory governance, and self-modeling without leaking raw logs or peer access. Classical cognitive architectures assume co-resident memory without enclaves or exogenous norms, while Large Language Model (LLM) agents store unencrypted transcripts and conflate observations with rules. We present the Digital Twin Brain (\textbf{DTBrain}), a Five-Hemisphere ($H_0$--$H_4$), Five-Faculty (Knowledge Graph $\mathrm{KG}$, Bayesian Network $\mathrm{BN}$, Production Rule Engine $\mathrm{PRE}$, Normative Rule Engine $\mathrm{NRE}$, Self-Model $\mathrm{SELF}$), Nine-Role architecture partitioned by privacy sensitivity. $H_0$ holds Raw Observation Source (\texttt{ROS}) custody; $H_1$ is a private enclave active in Mode~1 (encrypted Glass-Wall enclave, $3$ roles) or dormant at $0\text{ B}$ in Mode~2 (zero Personally Identifiable Information, PII). $H_2$ is the PII-free core, $H_3$ is a derived hemisphere, and $H_4$ holds blind-to-\texttt{ROS} \texttt{NRE}/\texttt{PRE} blocking peer dialogue (\texttt{HTTP 403}). We prove minimality, sufficiency, Kleene--Tarski closure, and Data Processing Inequality (DPI) preservation in Lean~4 (\texttt{v4.37.1}; $23$ theorems, $33$ lemmas, zero incomplete proofs). We evaluate the live Digital Twin Service (\texttt{DTS}) and Eidolon Domain Intelligence (\texttt{EDInt}) on \texttt{eidolonai.co.uk} (SHA-256: \texttt{0a3ad3c6af80ca2a}) across nine Digital Twin Query Language (\texttt{DTQL}) verbs on \texttt{AI4I 2020}, \texttt{Appliances Energy 2017}, and \texttt{Twin-2K-500} ($N=2{,}058$). Results yield $0.1078$ Brier and $0.9019$ AUROC ($4$-parent \texttt{DeltaBn} vs.\ $577$-feature baselines), \texttt{NRE} veto over a $0.9600$ \texttt{BN} posterior, $-0.4564$ \texttt{do}$(\cdot)$ surgery, $0$-call \texttt{HTTP 403} refusal, and $4{,}252.4\text{ ms}$ \texttt{EDInt} runtime across $285$ probes. This paper contributes a verified five-hemisphere architecture, a Lean~4 proof suite, and live multi-corpus validation for human and non-human DTs.
\end{abstract}

\section{Introduction}
\label{sec:intro}

Human-centred and cyber-physical Digital Twins must satisfy two conflicting goals. They require rich, lifelong cognitive modelling for causal reasoning, deontic governance, and self-assessment. Yet they must also enforce personal-data sovereignty so raw experiential histories never leak into downstream queries or neighbouring twins \cite{grieves2017digital,barricelli2019survey,okegbile2023human}.

Classical cognitive architectures such as ACT-R \cite{anderson2004actr}, SOAR \cite{laird2012soar}, LIDA \cite{franklin2014lida}, Global Workspace Theory \cite{baars1988cognitive}, and Sigma \cite{rosenbloom2016sigma} provide modular declarative and procedural memories. However, they treat every memory buffer as co-resident and lack cryptographic enclave boundaries, formal disclosure bounds, and exogenous statutory rule packs. Modern LLM-based memory agents \cite{park2023generative,packer2023memgpt,shinn2023reflexion} take another shortcut: they store raw transcripts in unencrypted vector databases and conflate empirical observations with normative obligations.

\textbf{Research Questions.} We address three questions in this paper:
\begin{itemize}
\item \textbf{RQ1 (Five-Hemisphere, Five-Faculty Architecture \& Privacy-Preserving Closure):} \textit{How can a cognitive architecture spanning five hemispheres ($H_0$--$H_4$), five faculties, and nine roles separate empirical custody ($H_0$) and guarded private inference ($H_1$) from public epistemic reasoning ($H_2$), derived composition ($H_3$), and exogenous norms ($H_4$) while preserving lattice closure and privacy bounds?}
\item \textbf{RQ2 (Formal Verification \& Unclamped Cognitive Dynamics):} \textit{How can causal belief synthesis, unclamped evidential accumulation, representational fidelity ($\Phi_{\text{rep}}$), cross-kernel consistency ($\kappa$), compositional inheritance, temporal forgetting, and $W_2$ drift be formalised, machine-checked, and measured under nominal and degraded regimes?}
\item \textbf{RQ3 (Live-Engine Validation Across Real Corpora):} \textit{Does a live Digital Twin Service (\texttt{DTS}) coupled with \texttt{EDInt} and \texttt{DTQL} achieve calibrated prediction, deterministic safeguarding dominance, peer-isolation zero-leakage, and cryptographic portability across industrial, smart-home, and human survey corpora?}
\end{itemize}

\textbf{Contributions.} We deliver five verified contributions:
\begin{enumerate}
\item \textbf{Five-Hemisphere $H_0$--$H_4$ Architecture and Five-Faculty Canonical Basis:} Extending the Glass Wall custody model of Paper~1~v2 \cite{dube2026dtpaper1}, we formalise \texttt{DTBrain} across five hemispheres ($H_0$--$H_4$) and five canonical faculties $\{\mathrm{KG}, \mathrm{BN}, \mathrm{PRE}, \mathrm{NRE}, \mathrm{SELF}\}$. Standalone \texttt{Obs} metadata is absorbed into $\mathrm{KG}[\mathrm{obs}]$, instantiating $9$ active roles ($1+3+3+0+2$) under Mode~1 and $6$ roles ($1+0+3+0+2$) under Mode~2. We prove pairwise minimality and generative sufficiency (Theorem~\ref{thm:canonical-5}), separate monotone lattice closure from non-monotone telemetry, and prove exogenous-norm DPI preservation (Theorem~\ref{thm:lattice-dpi}).
\item \textbf{Calibrated Causal Inference, Unclamped \texttt{Mneme}, and Cognitive Metrics:} We establish exact Variable Elimination (VE) complexity $\mathcal{O}(|V_{\text{anc}}|\cdot 2^{w+1})$ and interior Leaky Noisy-OR sensitivity (Proposition~\ref{prop:noisy-or}). We also formalise unclamped additive log-odds accumulation with Ebbinghaus decay and $W_2$ regime segmentation, six-dimensional $\Phi_{\text{rep}}$, $\kappa$, and commutative \texttt{CROSSOVER} (Proposition~\ref{prop:crossover}). Prompt-window token allocation is delegated to an external context-budgeting layer.
\item \textbf{Machine-Checked Lean~4 Verification:} Our self-contained Lean~4 (\texttt{v4.37.1}) proof artifact \cite{moura2021lean4} verifies $23$ theorems and $33$ private lemmas across eight invariant families without errors, warnings, incomplete proofs, or custom axioms.
\item \textbf{Deontic Safeguarding Dominance and Nine-Verb \texttt{DTQL} Verification:} Extending Paper~1~v2's blind-to-\texttt{ROS} rule packs \cite{dube2026dtpaper1}, we verify that \texttt{NRE} overrides an empirical \texttt{DeltaBn} posterior of $0.9600$ and that peer-twin \texttt{HTTP 403} isolation incurs $0$ faculty calls. We further verify Pearl \texttt{do}$(\cdot)$ causal surgery, live \texttt{RULES} and \texttt{INTROSPECT} execution, reflective \texttt{Self-TRACE}, cycle-free \texttt{CROSSOVER}, and $1$-byte \texttt{BACKUP}/\texttt{RESTORE} tamper rejection.
\item \textbf{Multi-Corpus Live Empirical Evaluation:} We validate the live runtime at \url{https://eidolonai.co.uk}, corroborated by live HTTPS logs, PostgreSQL telemetry, and enclave snapshots ($6/6$ SHA-256 checks). Benchmarks span \texttt{AI4I 2020} ($10{,}000$ cycles) \cite{matzka2020ai4i} and \texttt{Appliances Energy 2017} ($19{,}735$ episodes) \cite{candanedo2017appliances}. They also cover \texttt{Twin-2K-500} (\texttt{pid=1} and $N=2{,}058$ cohort, comparing $4$-parent \texttt{DeltaBn} against $577$-predictor Logistic Regression, Random Forest, and Gradient Boosted Trees) \cite{toubia2025twin2k500}, plus conflict and ablation stress tests.
\end{enumerate}

\section{Problem Decomposition, Literature Review, and Analytical Framework}
\label{sec:litreview}

Following a structured problem-component analysis, we decompose the central problem~$P$ into six orthogonal components $P_1$--$P_6$ and one integration chasm $P_{\text{int}}$. The first component, \textbf{cognitive architecture and reflective self-model closure ($P_1$)}, arises because established architectures (ACT-R \cite{anderson2004actr}, SOAR \cite{laird2012soar}, LIDA \cite{franklin2014lida}, GWT \cite{baars1988cognitive}, and Sigma \cite{rosenbloom2016sigma}) and LLM memory agents (Generative Agents \cite{park2023generative}, MemGPT \cite{packer2023memgpt}, and Reflexion \cite{shinn2023reflexion}) lack a Five-Hemisphere partition. They also lack a formal lattice-theoretic self-model separating monotone concept accumulation \cite{tarski1955lattice} from non-monotone runtime metrics and exogenous statutory norms. Closely coupled is \textbf{probabilistic belief synthesis and calibration ($P_2$)}: Bayesian Networks \cite{pearl1988probabilistic,koller2009probabilistic} and Leaky Noisy-OR gates \cite{fenton2018risk,diez1993parameter} suffer from miscalibration \cite{brier1950verification,guo2017calibration,naeini2015obtaining} and unquantified saturation when heuristic weights replace cross-validated empirical fitting \cite{corbett1995knowledge,conati2002using}.

A second pair of gaps concerns normative governance and structural fidelity. Under \textbf{exogenous deontic governance and cross-kernel consistency ($P_3$)}, defeasible and normative logics \cite{nute1994defeasible,benchcapon2003persuasion,alchourron1985agm} are rarely isolated from raw personal logs ($\mathcal{R}_{\mathcal{L}} \perp \mathrm{ROS}$). Nor are they coupled to probabilistic beliefs through an explicit cross-kernel coherence score $\kappa$ and tamper-evident cryptographic norm packs \cite{merkle1987digital,haber1991timestamp}. In parallel, \textbf{representational fidelity and compositional inheritance ($P_4$)} highlights that existing ontology and learner-modelling frameworks \cite{bull2007smili} lack both a unified six-dimension fidelity score $\Phi_{\text{rep}}$ and commutative multi-parent \texttt{CROSSOVER} pooling \cite{holland1992adaptation,shapiro2011crdt}.

The remaining components address temporal dynamics, privacy-preserving drift detection, and runtime unification. For \textbf{bounded-window context allocation and temporal memory survival ($P_5$)}, fixed-window truncation discards high-salience evidence. Rational forgetting models \cite{ebbinghaus1885memory,anderson1991reflections,averell2011form} instead require unclamped evidential accumulation coupled with reinforced exponential decay and clean context-budget handoff. Under \textbf{privacy-preserving telemetry and distributional drift detection ($P_6$)}, standard concept-drift detectors (DDM \cite{gama2004ddm}, ADWIN \cite{bifet2007adwin}, and Gama et al.\ \cite{gama2014survey}) and overlapping sliding windows attenuate shift magnitude. Optimal-transport 2-Wasserstein ($W_2$) \cite{villani2009optimal} over strictly disjoint windows preserves shift sensitivity under Information Bottleneck and $\varepsilon$-DP guarantees \cite{tishby1999information,cover2006elements,dwork2006calibrating,dwork2014algorithmic,belghazi2018mine}. Finally, the \textbf{macro integration chasm ($P_{\text{int}}$)} consists in unifying $P_1$--$P_6$ inside a live sovereign Digital Twin runtime across human and non-human regimes \cite{dube2026dtpaper1}.

Table~\ref{tab:dt2_comp} contrasts \texttt{DTBrain} against cognitive architectures, LLM memory agents, and probabilistic modelling comparators across capability dimensions $\mathcal{F}_1$--$\mathcal{F}_6$. Table~\ref{tab:dt2_trace} maps each problem component $P_i$ one-to-one to its research goal $G_i$, concrete \texttt{DTBrain} mechanism $S_i$, and live empirical probe.

\begin{table}[htbp]
\centering
\scriptsize
\caption{Comparative Architectural Analysis across Coded Dimensions $\mathcal{F}_1$--$\mathcal{F}_6$: \texttt{DTBrain} vs.\ Section~\ref{sec:litreview} Literature.}
\label{tab:dt2_comp}
\begin{tabularx}{\textwidth}{@{}L{0.75cm}YYYYL{3.5cm}@{}}
\toprule
Dim. & ACT-R / SOAR \cite{anderson2004actr,laird2012soar} & LIDA / GWT \cite{franklin2014lida,baars1988cognitive} & LLM Agents \cite{park2023generative,packer2023memgpt} & Standard BN / OLM \cite{koller2009probabilistic,bull2007smili} & \textbf{DTBrain (Ours)} \\
\midrule
$\mathcal{F}_1$ & Procedural / declarative & Workspace coalitions & Unencrypted vector log & Flat mastery graph & \textbf{5-Hemisphere $H_0$--$H_4$ (5 Faculties, 9/6 Roles)} \\
$\mathcal{F}_2$ & Subsymbolic activation & Attention broadcast & Heuristic reflection & Uncalibrated prior & \textbf{5-Fold CV BN + Noisy-OR} \\
$\mathcal{F}_3$ & Production firing & Behaviour network & Prompt guardrails & None & \textbf{Blind-to-\texttt{ROS} $H_4$ Nomos~+~$\kappa$} \\
$\mathcal{F}_4$ & None & None & None & Ad-hoc coverage & \textbf{6-Dim $\Phi_{\mathrm{rep}}$ + CROSSOVER} \\
$\mathcal{F}_5$ & Base-level decay & Transient buffer & FIFO truncation & Static window & \textbf{Unclamped Mneme + Ebbinghaus Decay} \\
$\mathcal{F}_6$ & Single-agent & Single-agent & Raw text leakage & Overlapping drift & \textbf{Disjoint $W_2$ + $\varepsilon$-DP + 403 Gate} \\
\bottomrule
\end{tabularx}
\end{table}

\begin{table}[htbp]
\centering
\scriptsize
\caption{1-to-1 Traceability Matrix Mapping Problem Components ($P_i$) to Research Goals ($G_i$), Mechanisms ($S_i$), and Empirical Checks.}
\label{tab:dt2_trace}
\begin{tabularx}{\textwidth}{@{}L{0.7cm}L{2.8cm}L{3.2cm}YL{3.2cm}@{}}
\toprule
$P_i$ & Literature Gap ($P_i$) & Research Goal ($G_i$) & DTBrain Mechanism ($S_i$) & Empirical Check \\
\midrule
$P_1$ & Unpartitioned self-model & 5-faculty basis + LFP + DPI & $H_0$--$H_4$ + \texttt{SelfKnowledgeLattice} & Thms.~\ref{thm:lattice-dpi}--\ref{thm:canonical-5} + Lean~4 \\
$P_2$ & Uncalibrated BNs & Calibrated VE inference & Cross-validated \texttt{DeltaBn} + Noisy-OR & Twin-2K 5-fold (7 models) \\
$P_3$ & Ungoverned inference & Deontic dominance + $\kappa$ & $H_4$ \texttt{NomosPack} + NRE floor + $\kappa$ & 0.9600 veto + $\kappa$ audit \\
$P_4$ & Missing fidelity/genetics & Unified $\Phi_{\text{rep}}$ + pooling & 6-dim $\Phi_{\text{rep}}$ + \texttt{CROSSOVER} & Ablation + 0-cycle XO \\
$P_5$ & Ad-hoc decay/caps & Unclamped odds + survival & Unclamped \texttt{Mneme} + \texttt{DecayEngine} & $\ell_{\max}=16{,}746.7$ + 84d \\
$P_6$ & Overlapping drift/PII & Disjoint $W_2$ + $\varepsilon$-DP & Disjoint $W_2$ + \texttt{EDInt} Cleanroom & Natural $W_2$ splits + 0 leaks \\
$P_{\text{int}}$ & Fragmented runtime & Live end-to-end substrate & \texttt{EDInt} + 9-verb \texttt{DTQL} + \texttt{DTS} & 9 verbs + 285 HTTPS + SHA-256 logs \\
\bottomrule
\end{tabularx}
\end{table}

\section{Five-Hemisphere, Five-Faculty Architecture and Sovereign Custody}
\label{sec:architecture}

\subsection{Five-Hemisphere \texorpdfstring{$H_0$--$H_4$}{H0-H4}, Nine-Role Partition, and Nine-Verb \texttt{DTQL}}
\label{sec:arch-partition}

\begin{figure}[htbp]
\centering
\includegraphics[width=0.96\textwidth]{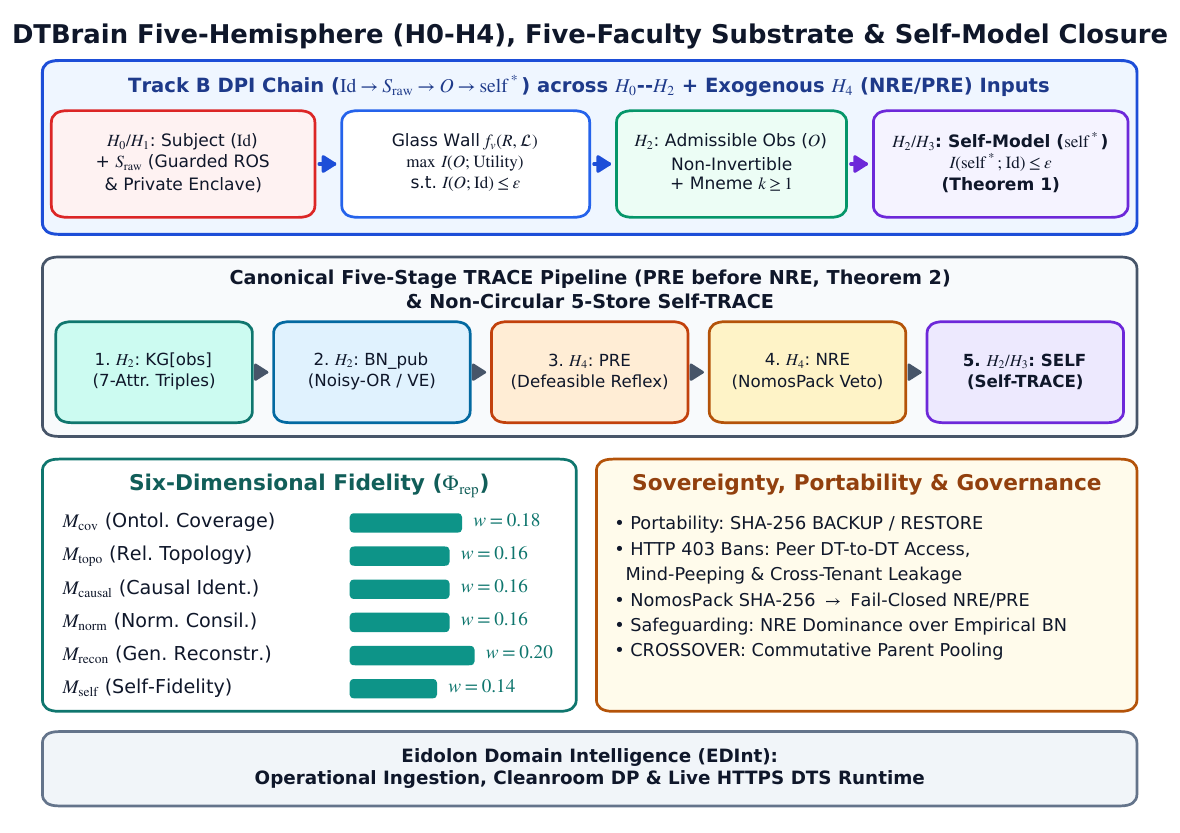}
\caption{The \texttt{DTBrain} five-hemisphere ($H_0$--$H_4$), five-faculty, nine-role substrate, five-stage \texttt{TRACE} derivation pipeline, Track~B DPI chain with exogenous $H_4$ (\texttt{NRE}/\texttt{PRE}) inputs, six-dimensional $\Phi_{\text{rep}}$ weights, and sovereignty interfaces.}
\label{fig:dt2-arch}
\end{figure}

We build directly on the observation-rooted Digital Twin custody model in Paper~1~v2 \cite{dube2026dtpaper1}. That work defines the Glass Wall Boundary, ROS-Enclave Custody (Mode~1: TOTP MFA \cite{mraihi2011totp}, HKDF-AES-256-GCM encryption, immutable HMAC-SHA256 audit chains \cite{krawczyk2010hmac,mcgrew2004gcm}, and dual-control break-glass passports), and Zero-Raw-Retention Custody (Mode~2: $0\text{ B}$ private enclave). Rather than repeating those cryptographic mechanics, this paper formalises how \texttt{DTBrain} organises its five canonical faculties $\mathcal{F} = \{\mathrm{KG}, \mathrm{BN}, \mathrm{PRE}, \mathrm{NRE}, \mathrm{SELF}\}$ across the Five-Hemisphere Complex $H = \{H_0, H_1, H_2, H_3, H_4\}$ with $\sigma_{H_1} \in \{\mathrm{active}, \mathrm{dormant}\}$ (Figure~\ref{fig:dt2-arch}). Standalone observation metadata is absorbed directly into $\mathrm{KG}[\mathrm{obs}]$ as 7-attribute triples $(\mathrm{subject}, \mathrm{predicate}, \mathrm{object}, \mathrm{prose}, \mathrm{logOdds}, \mathrm{frequencyK}, \mathrm{provenance})$. This yields $1+3+3+0+2=9$ canonical roles in Mode~1 and $1+0+3+0+2=6$ in Mode~2:
\begin{enumerate}
\item \textbf{$H_0 = \{\mathrm{KG}[\mathrm{ros\_priv} \mid \mathrm{ros\_pub}]\}$ ($1$ role, Append-Only Empirical Custody):} Holds consented raw experiential records (\texttt{ROS}). For $>0\%$ PII regimes (Mode~1), $H_0$ sits behind the Glass Wall; for $0\%$ PII industrial regimes (Mode~2), $H_0$ resides outside the Glass Wall as $\mathrm{KG}[\mathrm{ros\_pub}]$ \cite{dube2026dtpaper1}.
\item \textbf{$H_1$ ($3$ roles Active / $0$ roles Dormant, Guarded Private Enclave):} Under Mode~1 ($\sigma_{H_1} = \mathrm{active}$), $H_1(\mathrm{active}) = \{\mathrm{KG}_{\mathrm{priv}}, \mathrm{BN}_{\mathrm{priv}}, \mathrm{SELF}_{\mathrm{priv}}\}$ operates strictly behind the Glass Wall. Under Mode~2 ($\sigma_{H_1} = \mathrm{dormant}$), $H_1(\mathrm{dormant}) = \emptyset$ ($0\text{ B}$).
\item \textbf{$H_2 = \{\mathrm{KG}[\mathrm{obs}], \mathrm{BN}_{\mathrm{pub}}, \mathrm{SELF}_{\mathrm{pub}}\}$ ($3$ roles, Public Epistemic Core):} Operates exclusively on de-identified, lens-relative observations emitted across the non-invertible Glass Wall by $O_{\mathcal{L}} = f_v(R, \mathcal{L})$. It obeys the Track~B Data Processing Inequality (DPI) chain $\mathrm{Id} \to S_{\text{raw}} \to O$ with bounded identity leakage $I(O; \mathrm{Id}) \le \varepsilon$. Attributed triples populate $\mathrm{KG}[\mathrm{obs}]$, causal beliefs populate $\mathrm{BN}_{\mathrm{pub}}$, and reflective coherence is compiled into $\mathrm{SELF}_{\mathrm{pub}}$.
\item \textbf{$H_3 \le \operatorname{span}(H_2 \cup H_4)$ ($0$ new canonical roles, Elastic Derived Compositional Hemisphere):} Materialises transient, task-specific compositions (such as constrained planning or query views) strictly within the span of $H_2 \cup H_4$ without introducing new persistent faculty stores.
\item \textbf{$H_4 = \{\mathrm{NRE}, \mathrm{PRE}\}$ ($2$ exogenous roles, Normative Governance \& Expressive Sovereignty):} Houses exogenous statutory rules (\texttt{NRE}, sealed in SHA-256 content-addressed \texttt{NomosPack} bundles) and compiled defeasible reflexes (\texttt{PRE}). $H_4$ is statically blind to $H_0$ and $H_1$, governs admission triage and safeguarding verdicts, and blocks direct peer-twin dialogue with \texttt{HTTP 403}.
\end{enumerate}

External callers interact with a twin exclusively through the Digital Twin Query Language (\texttt{DTQL}) behind a two-stage sovereignty admission gate. Paper~1~v2 \cite{dube2026dtpaper1} defines five core operational verbs (\texttt{ASK}, \texttt{ASSERT}, \texttt{INFER}, \texttt{DETERMINE}, \texttt{TRACE}) plus two portability verbs (\texttt{BACKUP}, \texttt{RESTORE}) ($7$ total). Paper~2 extends the cognitive core with defeasible reflex evaluation (\texttt{RULES}) and reflective self-model auditing (\texttt{INTROSPECT}), yielding $9$ verbs executed live in Section~\ref{sec:results-dtql}.
Operationally, \texttt{DTBrain} pairs Paper~1~v2's custody modes with a five-hemisphere, five-faculty cognitive engine exposed through nine guarded \texttt{DTQL} verbs.

\subsection{Blind-to-\texttt{ROS} Rule-Bases (\texorpdfstring{$\mathcal{R}_{\mathcal{L}} \perp \mathrm{ROS}$}{R\_L perp ROS}) and Deontic Dominance}
\label{sec:arch-nre}

Only two faculties in \texttt{DTBrain} never originate from lived \texttt{ROS}: \texttt{NRE} and \texttt{PRE} in $H_4$. Following Paper~1~v2 \cite{dube2026dtpaper1}, laws and regulatory standards (such as Regulation (EU) 2023/1230 on machinery \cite{eu2023_1230}) are encoded strictly over closed-world ontology predicates $\mathcal{L}$ with zero raw-\texttt{ROS} references ($\mathcal{R}_{\mathcal{L}} \perp \mathrm{ROS}$).

Paper~2 extends this isolation boundary to runtime arbitration via \textbf{deontic safeguarding dominance}. When evaluating any proposed disclosure or action $a$ in state $s$, the \texttt{NRE} evaluator scans every prohibition floor $r \in \mathcal{N}_{\text{exo}}$ sealed inside a SHA-256 \texttt{NomosPack}. If any prohibition triggers on $s$, the verdict is unconditionally \texttt{REFUSED}, even if the empirical \texttt{BN} assigns high posterior probability (such as $P(a \mid \mathbf{E}) = 0.9600$ in our live \texttt{DeltaBn} probe). Only when zero prohibitions fire does control pass to the empirical \texttt{BN} threshold classifier.
Consequently, external safety and legal rules never touch private logs, and any triggered safety floor overrides even a $96\%$ optimistic statistical prediction.

\subsection{Lattice Closure vs.\ Non-Monotone Telemetry and Exogenous DPI}
\label{sec:arch-dpi}

A foundational distinction separates the \textbf{monotone concept lattice} from \textbf{non-monotone runtime telemetry}. Let $\mathcal{L}_{\text{SM}} = (\mathcal{P}_{\text{fin}}(\Sigma_{\text{self}}), \subseteq)$ be the finite-height powerset lattice of emergent self-predicates over a bounded vocabulary $\Sigma_{\text{self}}$, with join $\ell_1 \sqcup \ell_2 = \ell_1 \cup \ell_2$ and bottom $\bot = \emptyset$. Given admissible de-identified observations $O$, the lattice step operator $S_{\text{lat}}(\ell) = \ell \cup \mathrm{Preds}(O)$ is strictly monotone ($\ell_1 \subseteq \ell_2 \implies S_{\text{lat}}(\ell_1) \subseteq S_{\text{lat}}(\ell_2)$) and $\omega$-continuous. When \texttt{SelfKnowledgeLattice.compute\_fixed\_point} converges to $\mu S_{\text{lat}}$, it returns structural idempotence lattice uncertainty $0.0$. Every \texttt{SELF} snapshot pairs this directly with non-monotone diagnostic telemetry: \texttt{fidelity.\allowbreak{}overall\_divergence}, \texttt{concept\_count}, $W_2$ drift, empirical BN calibration uncertainty (Brier/ECE), $\kappa$, $\Phi_{\text{rep}}$, and a non-circular SHA-256 \texttt{Self-TRACE} digest over the five non-reflective stores ($\{\mathrm{KG}[\mathrm{obs}]\text{ attrs},\,\mathrm{KG}[\mathrm{obs}]\text{ topology},\,\mathrm{BN},\,\mathrm{NRE},\,\mathrm{PRE}\}$, excluding \texttt{SELF} to prevent circular hashing).

\begin{theorem}[Monotone Lattice Fixed Point and Exogenous-Norm DPI Preservation]
\label{thm:lattice-dpi}
Let $S_{\text{lat}} : \mathcal{L}_{\text{SM}} \to \mathcal{L}_{\text{SM}}$ be the concept-accumulation operator on finite-height lattice $\mathcal{L}_{\text{SM}}$. Let $\mathrm{self}^* = \mathcal{M}(O, \mathcal{N}_{\text{exo}}, \mathcal{R}_{\text{exo}})$ be the runtime self-model snapshot computed from Track~B observations $O$ (satisfying $\mathrm{Id} \to S_{\text{raw}} \to O$ with $I(O; \mathrm{Id}) \le \varepsilon$) and exogenous $H_4$ statutory norms $(\mathcal{N}_{\text{exo}}, \mathcal{R}_{\text{exo}})$ drawn under a non-identifying domain-pack selection policy ($(\mathcal{N}_{\text{exo}}, \mathcal{R}_{\text{exo}}) \perp (\mathrm{Id}, O)$). Then:
\begin{enumerate}
\item[(a)] By the Knaster--Tarski \cite{tarski1955lattice} and Kleene fixed-point theorems, iterating $S_{\text{lat}}^n(\bot)$ converges in $n \le |\Sigma_{\text{self}}|$ steps to the unique least fixed point $\mu S_{\text{lat}} = \bigcup_{n \ge 0} S_{\text{lat}}^n(\bot)$.
\item[(b)] Conditioned on non-identifying pack selection, the Data Processing Inequality and chain rule of mutual information yield $I(\mathrm{self}^*; \mathrm{Id}) \le I(O, \mathcal{N}_{\text{exo}}, \mathcal{R}_{\text{exo}}; \mathrm{Id}) = I(O; \mathrm{Id}) + I(\mathcal{N}_{\text{exo}}, \mathcal{R}_{\text{exo}}; \mathrm{Id} \mid O) \le \varepsilon$.
\end{enumerate}
\end{theorem}
\begin{proof}
Part~(a) holds because $\mathcal{L}_{\text{SM}}$ is a finite complete lattice and $S_{\text{lat}}(\ell) = \ell \cup \mathrm{Preds}(O)$ is inflationary and monotone, reaching $S_{\text{lat}}^{n+1}(\bot) = S_{\text{lat}}^n(\bot)$ in at most $|\mathrm{Preds}(O)| + 1$ steps. For Part~(b), $\mathrm{self}^*$ is a deterministic function of $(O, \mathcal{N}_{\text{exo}}, \mathcal{R}_{\text{exo}})$, so the Data Processing Inequality \cite{cover2006elements} gives $I(\mathrm{self}^*; \mathrm{Id}) \le I(O, \mathcal{N}_{\text{exo}}, \mathcal{R}_{\text{exo}}; \mathrm{Id})$. Under non-identifying pack selection, $(\mathcal{N}_{\text{exo}}, \mathcal{R}_{\text{exo}}) \perp (\mathrm{Id}, O)$ forces $I(\mathcal{N}_{\text{exo}}, \mathcal{R}_{\text{exo}}; \mathrm{Id} \mid O) = 0$, leaving $I(\mathrm{self}^*; \mathrm{Id}) \le I(O; \mathrm{Id}) \le \varepsilon$. When pack selection could act as a sensitive quasi-identifier (such as a pediatric or intensive-care clinical pack), \texttt{DTBrain} governs pack-selection metadata behind the Glass Wall rather than exposing raw pack identifiers to unprivileged consumers.
\end{proof}
Intuitively, the self-model grows its concept vocabulary deterministically until nothing new can be inferred. As long as rule-pack selection does not reveal private attributes, applying external laws to de-identified observations leaks zero extra personal information.

\subsection{Canonicity, Pairwise Minimality, and Generative Sufficiency of the Five-Faculty Basis}
\label{sec:arch-canonical}

A foundational architectural question is why \texttt{DTBrain} comprises \emph{exactly five} canonical faculties ($\mathcal{F} = \{\mathrm{KG}, \mathrm{BN}, \mathrm{PRE}, \mathrm{NRE}, \mathrm{SELF}\}$) instantiated into nine hemisphere roles ($1+3+3+0+2=9$ Active / $1+0+3+0+2=6$ Dormant). To state minimality and sufficiency rigorously, we define the semantic derivation span of any faculty subset.

\begin{definition}[Pure Semantic Derivation Span]
\label{def:span}
Let $\mathcal{S} \subseteq \mathcal{F}$ be a subset of typed faculty stores, $\mathrm{profile}$ a domain evaluation profile, and $P_\delta$ a content-addressed domain ontology and statutory data pack. The \textbf{semantic derivation span} $\operatorname{span}(\mathcal{S})$ is the closure of all representational and inferential contracts computable by pure, provenance-preserving derivation operators $d(\mathcal{S}; \mathrm{profile}, P_\delta)$ over $\mathcal{S}$ without auxiliary unmodelled memory or external oracles. A faculty $f_i \in \mathcal{F}$ is \emph{epistemically independent} of $\mathcal{F} \setminus \{f_i\}$, written $f_i \notin \operatorname{span}(\mathcal{F} \setminus \{f_i\})$, if no pure operator $d(\mathcal{F} \setminus \{f_i\}; \mathrm{profile}, P_\delta)$ satisfies the contract of $f_i$ across all admissible inputs.
\end{definition}

\begin{theorem}[Canonicity, Pairwise Minimality, and Generative Sufficiency of the Five-Faculty Basis]
\label{thm:canonical-5}
Let $\mathcal{F} = \{\mathrm{KG}, \mathrm{BN}, \mathrm{PRE}, \mathrm{NRE}, \mathrm{SELF}\}$ be the five-faculty set of \texttt{DTBrain}, where empirical \texttt{ROS} custody is instantiated as $\mathrm{KG}[\mathrm{ros}]$ in $H_0$ and lens-relative observation metadata is absorbed as 7-attribute triples into $\mathrm{KG}[\mathrm{obs}]$ in $H_2$, under the composition operator $\mathrm{TRACE} = \Pi_{\mathrm{SELF}} \circ \Pi_{\mathrm{NRE}} \circ \Pi_{\mathrm{PRE}} \circ \Pi_{\mathrm{BN}} \circ \Pi_{\mathrm{KG}}$. Under Definition~\ref{def:span}, $\mathcal{F}$ is a canonical generative basis for an observation-rooted Digital Twin:
\begin{enumerate}
\item[(a)] \textbf{Pairwise Epistemic Independence (Minimality):} For every faculty $f_i \in \mathcal{F}$, $f_i \notin \operatorname{span}(\mathcal{F} \setminus \{f_i\})$; removing or collapsing any single faculty induces semantic collapse, loss of causal or deontic expressiveness, or epistemic inconsistency.
\item[(b)] \textbf{Generative Sufficiency and Closure:} Every higher-order operational capability (perception, associative memory, causal diagnosis, procedural validation, normatively bounded action planning, and metacognitive self-audit) factors through a pure composition over $\mathcal{F}$ under $\mathrm{TRACE}$. Goal and preference hierarchies derive from \texttt{NRE} rather than requiring a sixth faculty, closing at the unique Kleene--Tarski least fixed point $\mu S_{\text{lat}}$ of Theorem~\ref{thm:lattice-dpi}(a).
\end{enumerate}
\end{theorem}
\begin{proof}
We establish Part~(a) by proving pairwise irreducibility for each $f_i \in \mathcal{F}$:
\begin{enumerate}
\item \emph{\texttt{KG} (Attributed Empirical \& Ontological Topology):} Instantiated as $\mathrm{KG}[\mathrm{ros}]$ in $H_0$, $\mathrm{KG}_{\mathrm{priv}}$ in $H_1$, and $\mathrm{KG}[\mathrm{obs}]$ in $H_2$, \texttt{KG} unifies sensory grounding (DPI $I(B; X) \le I(S_{\text{raw}}; X)$ \cite{cover2006elements}), Information Bottleneck attestation ($I(O; \mathrm{Id}) \le \varepsilon$ \cite{tishby1999information}) via 7-attribute triples, and multi-relational subsumption topology. Propositional \texttt{BN} variables cannot encode multi-relational ontologies without exponential blowup, and \texttt{PRE} rules cannot replace persistent entity-relation topology.
\item \emph{\texttt{BN} (Causal and Counterfactual Inference):} By Pearl's Causal Hierarchy \cite{pearl1988probabilistic}, Rung~1 association $P(y \mid x)$ is strictly contained in Rung~2 intervention $P(y \mid \mathrm{do}(x))$ and Rung~3 counterfactuals. Neither associative \texttt{KG} traversals nor monotonic deduction in \texttt{PRE} can compute interventional graph mutilations or belief propagation under unobserved confounding.
\item \emph{\texttt{PRE} (Stratified Defeasible Deduction):} \texttt{PRE} produces discrete, machine-verifiable syntactic proof objects $\pi$ and exact procedural mal-rule detection \cite{nute1994defeasible}. Continuous \texttt{BN} marginals cannot generate sound defeasible derivations without arbitrary thresholding, and \texttt{NRE} adjudicates deontic obligations rather than epistemic validity.
\item \emph{\texttt{NRE} (Exogenous Deontic Normativity and Hume's Is--Ought Boundary):} \texttt{KG}, \texttt{BN}, and \texttt{PRE} describe what \emph{is} the case. By Hume's is--ought guillotine, mandatory obligations, permissions, prohibitions, and statutory floors $(\mathrm{O}, \mathrm{P}, \mathrm{F}, \Phi)$ cannot be induced from empirical traces without committing the naturalistic fallacy. Lived experience informs \texttt{NRE} strictly through bounded channels (factual premises, revealed value salience $\succeq_V$ \cite{benchcapon2003persuasion}, and non-overriding soft preferences).
\item \emph{\texttt{SELF} (Reflective Meta-Evaluation Boundary):} Faculties \texttt{KG}, \texttt{BN}, \texttt{PRE}, and \texttt{NRE} look outward at the subject, domain, or statutes. Analogous to Tarski's undefinability and G\"odel's incompleteness meta-boundaries, first-order object faculties cannot audit their own calibration drift, cross-kernel consistency $\kappa$, or representational fidelity $\Phi_{\text{rep}}$. \texttt{SELF} is the unique reflective operator observing the other four faculties.
\end{enumerate}
For Part~(b), each capability factors explicitly over $\mathcal{F}$: perception and associative memory over $\mathrm{KG}$, causal diagnosis over $\{\mathrm{KG}, \mathrm{BN}\}$, procedural validation over $\{\mathrm{KG}, \mathrm{PRE}\}$, normatively constrained planning (including value hierarchies $\succeq_V$) over $\{\mathrm{KG}, \mathrm{BN}, \mathrm{PRE}, \mathrm{NRE}\}$, and metacognitive auditing over $\{\mathrm{KG}, \mathrm{BN}, \mathrm{PRE}, \mathrm{NRE}, \mathrm{SELF}\}$. By Theorem~\ref{thm:lattice-dpi}(a), the monotone self-knowledge closure converges finitely to $\mu S_{\text{lat}}$ without infinite regress.
\end{proof}
Conceptually, each of the five faculties performs an irreducible epistemic function: attributed empirical topology, causal intervention, defeasible rules, exogenous legal norms, and reflective self-checking. Instantiated across $H_0$--$H_4$, they cover perception, memory, causality, rules, ethics, goals, and self-auditing without requiring a sixth faculty.

\section{Mathematical Formalisms and Machine-Checked Proofs}
\label{sec:math}

\subsection{Bayesian Belief Synthesis: Exact VE Complexity and Noisy-OR Sensitivity}
\label{sec:math-bn}

For a query node $Q$ and evidence $\mathbf{E} = \mathbf{e}$ in \texttt{DeltaBn}, exact Variable Elimination (VE) first prunes non-ancestral barren nodes $V \setminus V_{\text{anc}}(Q, \mathbf{E})$, leaving the moralized ancestral subgraph $G_{\text{anc}}^m$ with induced treewidth $w$ \cite{koller2009probabilistic}. Exact VE using min-fill elimination ordering runs in time $\mathcal{O}(|V_{\text{anc}}| \cdot 2^{w+1})$, which scales exponentially in induced treewidth $w$ rather than graph depth.

When a binary node $Y$ has $k$ binary parents $\mathbf{X} = (X_1, \dots, X_k)$ parameterised via a clipped Leaky Noisy-OR gate \cite{diez1993parameter,fenton2018risk} with leak probability $p_{\text{leak}} \in (0, 1)$ and causal strengths $q_i \in (0, 1)$:
\begin{equation}
\label{eq:noisy-or}
P(Y = \mathrm{true} \mid \mathbf{X}) = \mathrm{clip}\!\left(1 - (1 - p_{\text{leak}})\prod_{i=1}^k (1 - q_i)^{X_i},\; 0.01,\; 0.99\right).
\end{equation}

\begin{proposition}[Interior Strict Sensitivity and Saturation Boundary]
\label{prop:noisy-or}
Let $\tilde{P}(\mathbf{X}) = 1 - (1 - p_{\text{leak}})\prod_{j=1}^k (1 - q_j)^{X_j}$. For any parent $X_i$ toggled from $0$ to $1$ while holding $\mathbf{X}_{-i}$ fixed, if $\tilde{P}(\mathbf{X}_{-i}, X_i=0) \ge 0.01$ and $\tilde{P}(\mathbf{X}_{-i}, X_i=1) \le 0.99$ (the unsaturated interior), then the causal sensitivity is strictly positive:
\[
\Delta P_i = P(Y=\mathrm{true} \mid X_i=1, \mathbf{X}_{-i}) - P(Y=\mathrm{true} \mid X_i=0, \mathbf{X}_{-i}) = (1 - p_{\text{leak}})\, q_i \prod_{j \ne i} (1 - q_j)^{X_j} > 0.
\]
Conversely, whenever $\tilde{P}(\mathbf{X}_{-i}, X_i=0) \ge 0.99$ (saturation under multiple high-$q_j$ parents), clipping yields $\Delta P_i = 0$.
\end{proposition}
In effect, every active causal factor pushes the probability of the outcome upward, and as long as the combined belief remains below the $0.99$ ceiling, each additional cause produces a measurable increase in risk or support.

\subsection{Unclamped \texttt{Mneme} Log-Odds Accumulation}
\label{sec:math-mneme}

When identical de-identified observations recur across $k \ge 1$ distinct \texttt{ROS} episodes, \texttt{Mneme} deduplicates them into a single canonical claim and accumulates signed evidential log-odds additively:
\begin{equation}
\label{eq:mneme-unclamped}
\ell_k = \ell_0 + \sum_{i=1}^{k} \Delta\ell_i, \qquad C_k = \sigma(\ell_k) = \frac{1}{1 + e^{-\ell_k}}.
\end{equation}
Crucially, \texttt{DTBrain} keeps $\ell_k$ \textbf{deliberately unclamped} in $\mathbb{R}$. Legacy cognitive engines often clamp log-odds at an arbitrary cap (such as $|\ell| \le 20$) to prevent floating-point saturation of $\sigma(\ell_k)$. That shortcut destroys evidential resolution: a claim observed $20$ times becomes indistinguishable from a physical regularity confirmed $19{,}702$ times, and subsequent contradictory evidence overturns both with identical speed. Keeping $\ell_k$ unbounded preserves exact Bayesian weight of evidence across $10^4+$ episodes while allowing downstream consumers to inspect either $\ell_k$ directly or the residual odds $-\log_{10}(e^{-\ell_k})$.

\textbf{Interaction with Temporal Decay and Concept Drift (Preventing Hysteresis).} A key operational question arises when a genuine regime shift occurs, such as sudden bearing wear-out on an industrial spindle or a life-status change in a human subject, after $19{,}702$ stationary confirmations ($\ell_{\max} = 16{,}746.7$). Relying purely on raw opposing log-odds increments would require $\sim 19{,}700$ contradictory episodes to overturn that accumulated mass, creating severe hysteresis. \texttt{DTBrain} prevents lock-in by coupling unclamped \texttt{Mneme} with two orthogonal dynamics (Section~\ref{sec:math-dynamics}). First, \texttt{DecayEngine} damps stale log-odds mass over wall-clock time via Ebbinghaus survival (Equation~\eqref{eq:decay}) when confirming observations cease. Second, whenever \texttt{ConceptDriftDetector} registers a distributional shift across disjoint windows ($W_2 \ge \tau_{\text{drift}}$, Equation~\eqref{eq:w2}), the runtime opens a \textbf{segmented belief epoch}. It archives the prior stationary belief mass into historical provenance and initialises fresh post-shift accumulation without erasing audit history.
Practically, \texttt{Mneme} counts every confirming episode in log-odds space so a ten-thousand-times verified pattern is not shaken by a single glitch. Meanwhile, time-based forgetting and $W_2$ drift alerts open a new belief epoch whenever the environment genuinely shifts.

\subsection{Representational Fidelity (\texorpdfstring{$\Phi_{\text{rep}}$}{Phi-rep}), Consistency (\texorpdfstring{$\kappa$}{kappa}), and Deficit (\texorpdfstring{$Q$}{Q})}
\label{sec:math-phi}

The \texttt{RepresentationalFidelityEvaluator} computes overall representativeness $\Phi_{\text{rep}} \in [0, 1]$ and representational deficit $Q = 1 - \Phi_{\text{rep}}$ as a convex combination of six dimensions with fixed weights $\mathbf{w} = (0.18, 0.16, 0.16, 0.16, 0.20, 0.14)$:
\begin{equation}
\label{eq:phi-rep}
\Phi_{\text{rep}} = \mathrm{clip}_{[0,1]}\!\left(0.18 M_{\text{cov}} + 0.16 M_{\text{topo}} + 0.16 M_{\text{causal}} + 0.16 M_{\text{norm}} + 0.20 M_{\text{recon}} + 0.14 M_{\text{self}}\right),
\end{equation}
where each sub-score lies in $[0, 1]$ (defaulting to $0$ when its underlying graph or rule base is empty):
\begin{small}
\begin{align*}
M_{\text{cov}} &= \mathrm{clip}_{[0,1]}\!\left(0.30\,u_{\text{KG}} + 0.25\,\frac{|V_{\text{KG}}^{\text{spec}}|}{|V_{\text{KG}}|} + 0.20\,\frac{|V_{\text{KG}}^{\text{atom}}|}{|V_{\text{KG}}|} + 0.25\,f_{\text{dom}}\right), \\
M_{\text{topo}} &= \mathrm{clip}_{[0,1]}\!\left(0.30\,\min\!\left(1, \frac{|E_{\text{nonhub}}|}{0.35\,|E_{\text{uniq}}|}\right) + 0.25\,\min\!\left(1, \max\!\left(0.1, \frac{|E_{\text{uniq}}|/|V_{\text{KG}}| - 0.75}{0.65}\right)\right) \right. \\
&\qquad\qquad\qquad \left. + 0.25\,\min\!\left(1, \frac{L_{\text{KG}}}{3}\right) + 0.20\,\hat{H}(P_{\text{KG}})\right), \\
M_{\text{causal}} &= \mathrm{clip}_{[0,1]}\!\left(0.35\,\min\!\left(1, \frac{|V_{\text{BN}}^{\text{conn}}|}{0.70\,|V_{\text{BN}}|}\right) + 0.25\,\frac{|M_{\text{BN}}|}{|V_{\text{BN}}|} + 0.20\,\min\!\left(1, \frac{L_{\text{BN}}}{2}\right)\mathbf{1}_{|E_{\text{BN}}|>0} + 0.20\,s_{\text{cf}}\right), \\
M_{\text{norm}} &= \mathrm{clip}_{[0,1]}\!\left(0.40\,r_{\text{cons}} + 0.25\,r_{\text{dec}} + 0.20\,\min\!\left(1, \frac{|\mathcal{R}_{\text{NRE}}| + |\mathcal{R}_{\text{PRE}}|}{4}\right) + 0.15\,\min(1, |\mathcal{P}_{\text{val}}|)\right), \\
M_{\text{recon}} &= \frac{1}{|Q|}\sum_{q \in Q}\mathrm{Score}\!\left(\mathrm{Query}(\mathrm{DTBrain}, q)\right), \\
M_{\text{self}} &= \begin{cases}
\mathrm{clip}_{[0,1]}\!\left(0.40\,\kappa + 0.25\,\mathrm{cal} + 0.35\,\mathrm{Completeness}(\mathrm{SelfConcept})\right), & \text{with empirical calibration,} \\
\min\!\left(0.90,\; \mathrm{clip}_{[0,1]}\!\left(\dfrac{0.40\,\kappa + 0.35\,\mathrm{Completeness}(\mathrm{SelfConcept})}{0.75}\right)\right), & \text{unverified prior,}
\end{cases}
\end{align*}
\end{small}
with triple uptake $u_{\text{KG}} = \min(1, |E_{\text{KG}}|/|O_{\text{triple}}|)$ ($1$ when $|O_{\text{triple}}|=0$), non-generic typed node ratio $|V_{\text{KG}}^{\text{spec}}|/|V_{\text{KG}}|$, atomic-label ($\le 95$ chars) ratio $|V_{\text{KG}}^{\text{atom}}|/|V_{\text{KG}}|$, domain-facet score $f_{\text{dom}} = \min(1, |\mathcal{T}_{\text{KG}}|/3)$ (or structured curriculum-facet coverage), deduplicated directed edges $E_{\text{uniq}}$ and non-hub edges $E_{\text{nonhub}}$, directed KG path depth $L_{\text{KG}}$, normalised Shannon predicate entropy $\hat{H}(P_{\text{KG}})$ ($0.5$ for a single predicate), connected BN nodes $V_{\text{BN}}^{\text{conn}}$ ($\deg \ge 1$), marginal coverage $|M_{\text{BN}}|/|V_{\text{BN}}|$, causal chain depth $L_{\text{BN}}$, counterfactual marginal sensitivity $s_{\text{cf}} \in [0,1]$, NRE--PRE deontic alignment and decision ratios $r_{\text{cons}} = |\mathcal{D}_{\text{aligned}}|/|\mathcal{D}_{\text{NRE}}|$ and $r_{\text{dec}} = |\mathcal{D}_{\text{dec}}|/|\mathcal{D}_{\text{NRE}}|$ (both $1$ when $|\mathcal{D}_{\text{NRE}}|=0$, and fail-closed on empty PRE when $|\mathcal{D}_{\text{NRE}}|>0$), value preferences $\mathcal{P}_{\text{val}}$, canonical competency questions $Q$ ($|Q|=6$ generic or $8$ curriculum), empirical calibration score $\mathrm{cal} = \mathrm{clip}_{[0,1]}(1 - \overline{\mathrm{ECE}})$, and weighted self-concept completeness $\mathrm{Completeness}(\mathrm{SelfConcept}) \in [0,1]$. Whenever $\Phi_{\text{rep}} < 0.85$, the diagnostic prescriber emits missing-observation templates $\Delta_{\text{ROS}} = \{(d, \tau_d, \gamma_d) : M_d < \tau_d,\; \gamma_d = w_d (\tau_d - M_d)\}$ targeting the weakest dimension(s) $d$ with expected gain $\gamma_d$.

Cross-Kernel Consistency $\kappa \in [0, 1]$ (\texttt{CrossKernelConsistency}, coherence threshold $\tau_{\kappa}=0.70$) averages pairwise coherence across (a) proposed-act deontic/BN alignment $s_{\text{act}}$ (included whenever $a$ and $v_{\text{norm}}(a)$ are present, with BN marginal $p_{\text{bn}}(a)$ looked up under $a$ or \texttt{act\_}$a$) and (b) KG-fact vs.\ BN-claim confidence agreement $s_{\text{kg,bn}}$ over each matched claim identifier with $\Delta = |c_{\text{kg}} - p_{\text{bn}}|$:
\begin{small}
\begin{align*}
s_{\text{act}} &= \begin{cases}
0.95, & \text{if } p_{\text{bn}}(a) \text{ is absent (unmapped in BN)}, \\
0.30, & \text{if } p_{\text{bn}}(a) > 0.75 \text{ and } v_{\text{norm}}(a) = \mathrm{false} \text{ (dissonance)}, \\
0.80, & \text{if } p_{\text{bn}}(a) < 0.25 \text{ and } v_{\text{norm}}(a) = \mathrm{true}, \\
1.00, & \text{otherwise},
\end{cases} \\
s_{\text{kg,bn}} &= \begin{cases}
\max(0,\, 1 - \Delta), & \text{if } \Delta > 0.45 \text{ (epistemic divergence)}, \\
1 - 0.5\,\Delta, & \text{if } \Delta \le 0.45,
\end{cases}
\end{align*}
\end{small}%
yielding $\kappa = \mathrm{clip}_{[0,1]}\!\left(\frac{1}{|S|}\sum_{s \in S} s\right)$ (with $\kappa = 1$ when $S = \emptyset$).
\textbf{Design Rationale for Outer Weights and Diagnostic Threshold ($\tau_{\Phi} = 0.85$).} The six outer weights reflect an epistemic-first hierarchy. Competency reconstruction ($w_{\text{recon}} = 0.20$) and ontological coverage ($w_{\text{cov}} = 0.18$) carry the largest share because a twin lacking typed coverage or failing competency queries cannot support downstream reasoning. Relational topology ($0.16$), causal identifiability ($0.16$), and normative consilience ($0.16$) receive equal weight across the core reasoning kernels. Reflective self-fidelity ($w_{\text{self}} = 0.14$) audits calibration and coherence without double-counting base faculties. Crucially, $\tau_{\Phi} = 0.85$ is an \textbf{aspirational diagnostic target} that guides missing-observation prescriptions $\Delta_{\text{ROS}}$ rather than a binary operational rejection gate. Live workspaces below target, such as the $4$-observation \texttt{DTQL} subject at $\Phi_{\text{rep}} = 0.6715$ (Section~\ref{sec:results-dtql}) or the \texttt{Twin-2K-500} rich twin at $\Phi_{\text{rep}} = 0.7379$ (Figure~\ref{fig:dt2-faculties}B), serve queries normally while exposing the exact sub-dimensions (such as $M_{\text{norm}} = 0.450$) where new data yields the highest gain $\gamma_d$. Fully typed single-subject snapshots exceed target ($\Phi_{\text{rep}} \in [0.8608, 0.8757]$, Table~\ref{tab:triad}).
Taken together, $\Phi_{\text{rep}}$ grades how complete and structurally sound a twin's mental model is across six facets. It places the greatest weight on answering competency questions over a typed ontology, uses $0.85$ as an enrichment guide, and pairs with $\kappa$ to verify agreement between probabilities, legal rules, and the knowledge graph.

\subsection{Compositional \texttt{CROSSOVER} Pooling and Commutativity}
\label{sec:math-crossover}

Given $m \ge 2$ parent twin genomes $\{G_1, \dots, G_m\}$ with normalised fitness weights $w_p \ge 0$, $\sum_{p=1}^m w_p = 1$, the compositional \texttt{CROSSOVER} operator pools homologous phase-code entries $e_p$ across parents into a single consolidated offspring entry with pooled confidence $\bar{c} = \sum_{p} w_p c_p$ and unioned provenance.
\begin{proposition}[\texttt{CROSSOVER} Parent-Order Commutativity]
\label{prop:crossover}
Under \texttt{RECOMBINANT} homologous phase consolidation with normalised fitness weights $\{w_p\}_{p=1}^m$, the multiset of pooled offspring confidence scores is invariant under any permutation $\pi \in S_m$ of the parent sequence: $\mathrm{Confs}(\mathrm{CROSSOVER}(G_{\pi(1)}, \dots, G_{\pi(m)})) = \mathrm{Confs}(\mathrm{CROSSOVER}(G_1, \dots, G_m))$.
\end{proposition}
\begin{proof}
Addition over $\mathbb{R}$ is commutative and associative, so $\sum_{p} w_{\pi(p)} c_{\pi(p)} = \sum_p w_p c_p$ for every homologous phase locus, while non-homologous loci are cloned independently with identical weight-scaled confidences.
\end{proof}
Order-invariantly, combining multiple reference twin templates yields the exact same merged beliefs regardless of the order in which the parent templates are supplied.

\subsection{Expressive Context Interface, Ebbinghaus Survival, and Disjoint \texorpdfstring{$W_2$}{W2} Drift}
\label{sec:math-dynamics}

When \texttt{DTBrain}'s expressive boundary renders multi-faculty cognitive state into a bounded LLM prompt, it delegates token selection and window budgeting to an external context-budgeting layer, keeping prompt-headroom governance decoupled from the five-faculty inference substrate.

Temporal belief survival in \texttt{DecayEngine} follows Ebbinghaus-reinforced exponential decay in log-odds space \cite{ebbinghaus1885memory,anderson1991reflections,averell2011form}. With base half-life $t_{1/2} = 14.0\text{ days}$ and reinforcement multiplier $\gamma = 1.6$, stability after $k \ge 1$ reinforcements is $S(k) = (t_{1/2} \cdot \gamma^{k-1}) / \ln 2$, giving survival factor $\exp(-\Delta t / S(k))$ and idle-interval decayed log-odds:
\begin{equation}
\label{eq:decay}
\tilde{\ell}(\Delta t) = \ell_0 + \exp\!\left(-\frac{\Delta t}{S(k)}\right)(\tilde{\ell}_0 - \ell_0).
\end{equation}
Coupling unclamped \texttt{Mneme} accumulation (Equation~\eqref{eq:mneme-unclamped}) with temporal forgetting when episode $i$ arrives at an irregular timestamp $t_i > t_{i-1}$ yields the joint timestamped recurrence:
\begin{equation}
\label{eq:joint-mneme-decay}
\tilde{\ell}(t_i) = \ell_0 + \exp\!\left(-\frac{t_i - t_{i-1}}{S(k_{i-1})}\right)\!\bigl(\tilde{\ell}(t_{i-1}) - \ell_0\bigr) + \Delta\ell_i, \qquad k_i = k_{i-1} + 1,
\end{equation}
which reduces to Equation~\eqref{eq:mneme-unclamped} in the batch limit ($t_i - t_{i-1} \to 0$) and resets into a new segmented belief epoch ($\tilde{\ell} \leftarrow \ell_0 + \Delta\ell_i$, $k \leftarrow 1$, archiving prior mass into immutable provenance) whenever distributional drift triggers.

Finally, \texttt{ConceptDriftDetector} maintains strictly disjoint reference ($W_{\text{ref}}$) and recent ($W_{\text{recent}}$) empirical buffers ($W_{\text{ref}} \cap W_{\text{recent}} = \emptyset$) and computes the exact 1D 2-Wasserstein distance \cite{villani2009optimal}:
\begin{equation}
\label{eq:w2}
W_2(P_{\text{recent}}, P_{\text{ref}}) = \left(\int_0^1 \left|F_{\text{recent}}^{-1}(u) - F_{\text{ref}}^{-1}(u)\right|^2 du\right)^{1/2},
\end{equation}
flagging drift whenever $W_2 \ge \tau_{\text{drift}}$ ($\tau_{\text{drift}} = 0.25$).
Over time, unreinforced one-off observations fade back toward a neutral $0.50$ prior over weeks, whereas repeated patterns persist; whenever recent attitudes diverge sharply from non-overlapping historical windows, $W_2$ flags drift immediately.

\subsection{Machine-Checked Formal Verification in Lean~4}
\label{sec:math-lean4}

To eliminate informal proof gaps, we formalise eight \texttt{DTBrain} invariants in a self-contained Lean~4 (\texttt{v4.37.1}) module (\texttt{DtPaper2Proofs.lean}) \cite{moura2021lean4} with zero external dependencies (archived in Zenodo record~\texttt{25021551}). The module compiles cleanly with \textbf{$0$ errors, $0$ warnings, $0$~\texttt{sorry}s, and $0$ custom axioms}. It proves $23$ main theorems supported by $33$ private structural lemmas (Table~\ref{tab:lean4}).

\begin{table}[htbp]
\centering
\scriptsize
\caption{Machine-Checked Lean~4 (\texttt{v4.37.1}) Formal Verification Summary ($8$ Families, $23$ Main Theorems + $33$ Private Lemmas; $0$ Errors, $0$ Warnings, $0$~\texttt{sorry}s, $0$ Custom Axioms).}
\label{tab:lean4}
\begin{tabularx}{\textwidth}{@{}llYl@{}}
\toprule
Family & Theorem(s) & Formal Invariant Machine-Checked & Proof Method \\
\midrule
1 & Thms.~1a--1e & Fixed-point Leaky Noisy-OR conservation ($P + r = D$), $[0, D]$ bounds, append monotonicity, interior strict sensitivity, and general saturation at $D$ & Structural induction + \texttt{omega} \\
2 & Thms.~2a--2b & Unclamped \texttt{Mneme} log-odds batch additivity ($\ell_0 + (k_1+k_2)\Delta\ell$) and strict monotonicity in $k$ for $\Delta\ell > 0$ & Integer arithmetic + \texttt{omega} \\
3 & Thms.~3a, 3a', 3b--3c & Five-hemisphere $H_0$--$H_4$ partition ($1+3+3+0+2=9$ Mode~1; $1+0+3+0+2=6$ Mode~2; $0\text{ B}$ $H_1$ in Mode~2), 7-attribute $\mathrm{KG}[\mathrm{obs}]$ binding (\texttt{thm\_kg\_obs\_triple\_binds\_to\_h2\_kg}), and 5-faculty minimality \& sufficiency & Decidable check + induction \\
4 & Thms.~4a--4c & Finite-lattice Kleene--Tarski LFP convergence in $\le N$ steps, LFP uniqueness, and exogenous-norm discrete Markov $L_1$ DPI preservation & Lattice induction + swap \\
5 & Thms.~5a--5b & \texttt{CROSSOVER} parent-order commutativity across arbitrary loci and topological-rank DAG acyclicity preservation & List induction + rank check \\
6 & Thms.~6a--6c & Exogenous \texttt{NRE} prohibition forces \texttt{REFUSED} over any BN posterior; clean pack defers to 3-way BN; value-hierarchy non-defeasibility & Structural induction over rules \\
7 & Thms.~7a--7b & \texttt{SELF} snapshot conservation ($\text{cov} + \text{unc} = D$), $[0, D]$ bounds, antitonicity, and 5-faculty Cantor-digest mutation sensitivity & Algebraic + Cantor injectivity \\
8 & Thms.~8a--8b & Two-stage \texttt{DTQL} gateway denies peer twins (\texttt{HTTP 403}, $0$ faculty calls, $0\text{ B}$) and unpassported callers; admitted callers dispatch with exact parity & Exhaustive case split + induction \\
\bottomrule
\end{tabularx}
\end{table}
\textbf{Discrete-to-Float64 Abstraction Boundary and Overflow Safeguards.} Our Lean~4 proofs verify exact algebraic invariants over discrete integers and fixed-point denominators ($P + r = D$, integer $\ell_k \in \mathbb{Z}$), whereas the live \texttt{DTS} service executes over IEEE-754 \texttt{float64} arithmetic. Unclamped \texttt{Mneme} log-odds reach $\ell_{\max} = 16{,}746.70$, where naive $\exp(\ell)$ overflows \texttt{float64} ($> 709.78$). To prevent numerical divergence, the runtime evaluates probabilities through the overflow-safe piecewise logistic sigmoid:
\begin{equation}
\label{eq:safe-sigmoid}
\sigma(\ell) = \begin{cases}
\dfrac{1}{1 + e^{-\ell}}, & \ell \ge 0, \\[8pt]
\dfrac{e^{\ell}}{1 + e^{\ell}}, & \ell < 0,
\end{cases}
\end{equation}
paired with log-sum-exp normalisation and exact log-domain residual odds ($-\log_{10}(e^{-\ell_k}) = \ell_k / \ln 10$). While $\sigma(\ell_k)$ saturates gracefully to $1.0$ in \texttt{float64} for $\ell_k \ge 37$, the underlying signed log-odds $\ell_k$ and certainty score $\ell_k / \ln 10$ retain full finite precision without overflow or NaN propagation.
Every critical safety claim, from probability conservation and zero-byte Mode~2 enclaves to legal floor dominance and zero-call peer blocking, is mechanically verified in Lean~4. The live floating-point runtime pairs these guarantees with overflow-safe arithmetic so large log-odds counts never crash or distort rankings.

\section{Live-Engine Evaluation, \texttt{EDInt} Workspaces, and Empirical Results}
\label{sec:results}

\subsection{Theory-to-Experiment Verification Matrix}
\label{sec:results-matrix}

Table~\ref{tab:t2e} links each formal claim and machine-checked theorem directly to its live empirical table, figure, and measured verdict. Deterministic $100\%$/$0\%$ invariants, such as $0\text{ B}$ Mode~2 enclaves, $0$ \texttt{ROS}-ID leaks, $0$ raw-\texttt{ROS} references in rule packs, $0$ faculty calls on peer \texttt{HTTP 403} refusals, and $100\%$ tamper rejection, appear in structured tables rather than flat charts. Visual figures are reserved for distributions, trade-off curves, latencies, and non-ideal degradation sweeps. \textbf{Artifact Availability:} The standalone Lean~4 (\texttt{v4.37.1}) proof suite, figure-generation scripts, and live JSON benchmark evidence are archived on Zenodo at \url{https://doi.org/10.5281/zenodo.25021551}.

\begin{table}[htbp]
\centering
\scriptsize
\caption{Theory-to-Experiment Verification Matrix Mapping Formal Claims and Lean~4 Theorems to Live Empirical Artifacts.}
\label{tab:t2e}
\begin{tabularx}{\textwidth}{@{}L{2.8cm}L{2.5cm}YL{2.3cm}L{3.1cm}@{}}
\toprule
Formal Claim & Formal / Lean~4 Ref. & Live Experimental Probe & Artifact & Verdict \\
\midrule
$H_0$--$H_4$ partition \& $0\text{ B}$ Mode~2 & Lean Thms.~3a, 3a' & 3-corpus live HTTPS \texttt{EDInt} onboarding & Table~\ref{tab:triad}, Fig.~\ref{fig:dt2-triad}A & $1+3+3+0+2=9$ / $6$; $0\text{ B}$ $H_1$ \\
5-Faculty canonicity \& minimality & Paper Thm.~\ref{thm:canonical-5}; Lean Thms.~3b--3c & 5-faculty footprint + ablation + NRE dominance & Tables~\ref{tab:triad},\,\ref{tab:gov},\,\ref{tab:seven_faculties} & Minimal \& sufficient basis \\
Exogenous DPI \& LFP closure & Paper Thm.~\ref{thm:lattice-dpi}; Lean Thms.~4a--4c & \texttt{SelfKnowledge\allowbreak{}Lattice} + leak audit & Table~\ref{tab:seven_faculties}, \S\ref{sec:results-cohort} & 2 iters; $0$ \texttt{ROS}-ID leaks \\
Leaky Noisy-OR conservation & Lean Thms.~1a--1e; Paper Prop.~\ref{prop:noisy-or} & 0--3 parent sweep + 5-fold CV & Tables~\ref{tab:stress},\,\ref{tab:bn_cv}, Fig.~\ref{fig:dt2-bn} & $0.0500 \to 0.9626$; AUROC $0.9019$ \\
Unclamped \texttt{Mneme} log-odds & Lean Thms.~2a--2b & Live $\Pi_1$ sweep ($k \le 64$) + full corpora & Table~\ref{tab:triad}, Fig.~\ref{fig:dt2-triad}B & $\ell_{\max}=16{,}746.7$ ($0$ caps) \\
\texttt{NRE} safeguarding dominance & Lean Thms.~6a--6c & 0.9600 BN vs.\ clean control + \texttt{NomosPack} & Table~\ref{tab:gov}, \S\ref{sec:results-dtql} & Fault \texttt{REFUSED}; clean \texttt{accepted} \\
\texttt{SELF} calibration \& hash replay & Lean Thms.~7a--7b & 3-corpus \texttt{SELF} + $0.01$ BN shift & Tables~\ref{tab:triad},\,\ref{tab:seven_faculties}, Fig.~\ref{fig:dt2-faculties} & $\Phi_{\text{rep}}\in[0.8608,0.8757]$; shift caught \\
6-dim $\Phi_{\text{rep}}$ \& $\kappa$ separation & Paper \S\ref{sec:math-phi} & Sparse/rich + ablation + conflict stress & Tables~\ref{tab:stress},\,\ref{tab:gov}, Fig.~\ref{fig:dt2-triad}C & $\Phi_{\text{rep}}: 0.5576 \to 0.1328$ \\
\texttt{CROSSOVER} commutativity & Paper Prop.~\ref{prop:crossover}; Lean Thms.~5a--5b & Live HTTPS parent pooling + BN DAG check & \S\ref{sec:results-dtql}, \S\ref{sec:results-cohort} & 4-entry parity; $0$ cycles \\
Ebbinghaus decay \& natural $W_2$ & Paper \S\ref{sec:math-dynamics} & Live burst/dispute + 84d KG + 5 splits & Fig.~\ref{fig:dt2-decay-drift} & $0.5086$ vs $0.7622$; $W_2 \le 0.1447$ \\
Peer \texttt{HTTP 403} zero-leakage & Lean Thms.~8a--8b & Triage + spy + 285 live HTTPS probes & Table~\ref{tab:gov}, Fig.~\ref{fig:dt2-live} & $0$ calls on 403; $275\times 200$, $10\times 403$ \\
9-verb \texttt{DTQL} \& log proof & Paper \S\ref{sec:results-dtql} & Pearl \texttt{do}, \texttt{RULES}, \texttt{INTROSPECT}, tamper & Fig.~\ref{fig:dt2-workspaces}, Table~\ref{tab:gov} & ATE $-0.4564$; SHA-256 $6/6$ checks \\
\bottomrule
\end{tabularx}
\end{table}

\subsection{Live \texttt{EDInt} Single-Subject Brains and Sovereign Human Workspace}
\label{sec:results-triad}

Building on the three-regime privacy continuum in Paper~1~v2 \cite{dube2026dtpaper1}, we onboard three public corpora into live persisted \texttt{EDInt} workspaces via the production HTTPS API. The corpora are \texttt{AI4I 2020} ($10{,}000$ machining cycles, Mode~2 Zero-Raw-Retention Custody, $0\%$ PII) \cite{matzka2020ai4i}, \texttt{Appliances Energy 2017} ($19{,}735$ smart-home episodes, Mode~1 ROS-Enclave Custody, $\sim 50\%$ PII) \cite{candanedo2017appliances}, and \texttt{Twin-2K-500} participant \texttt{pid=1} (Mode~1 ROS-Enclave Custody, $100\%$ PII; age $30\text{--}49$, \textit{Some college, no degree}, \textit{Midwest}) \cite{toubia2025twin2k500}. All three regimes record $0$ \texttt{ROS}-ID leaks and $100.0\%$ disclosure coverage. Whereas Paper~1~v2 evaluates a single-episode narrative slice for \texttt{pid=1}, Paper~2 ingests \texttt{pid=1}'s full $31$-block / $236$-question trace ($45.7\text{ KiB}$ Private \texttt{ROS} in $H_0$/$H_1$) so multi-faculty \texttt{KG}, \texttt{BN}, and \texttt{SELF} metrics reflect complete single-subject depth without cross-subject mind-melding.

\begin{figure}[htbp]
\centering
\includegraphics[width=0.96\textwidth]{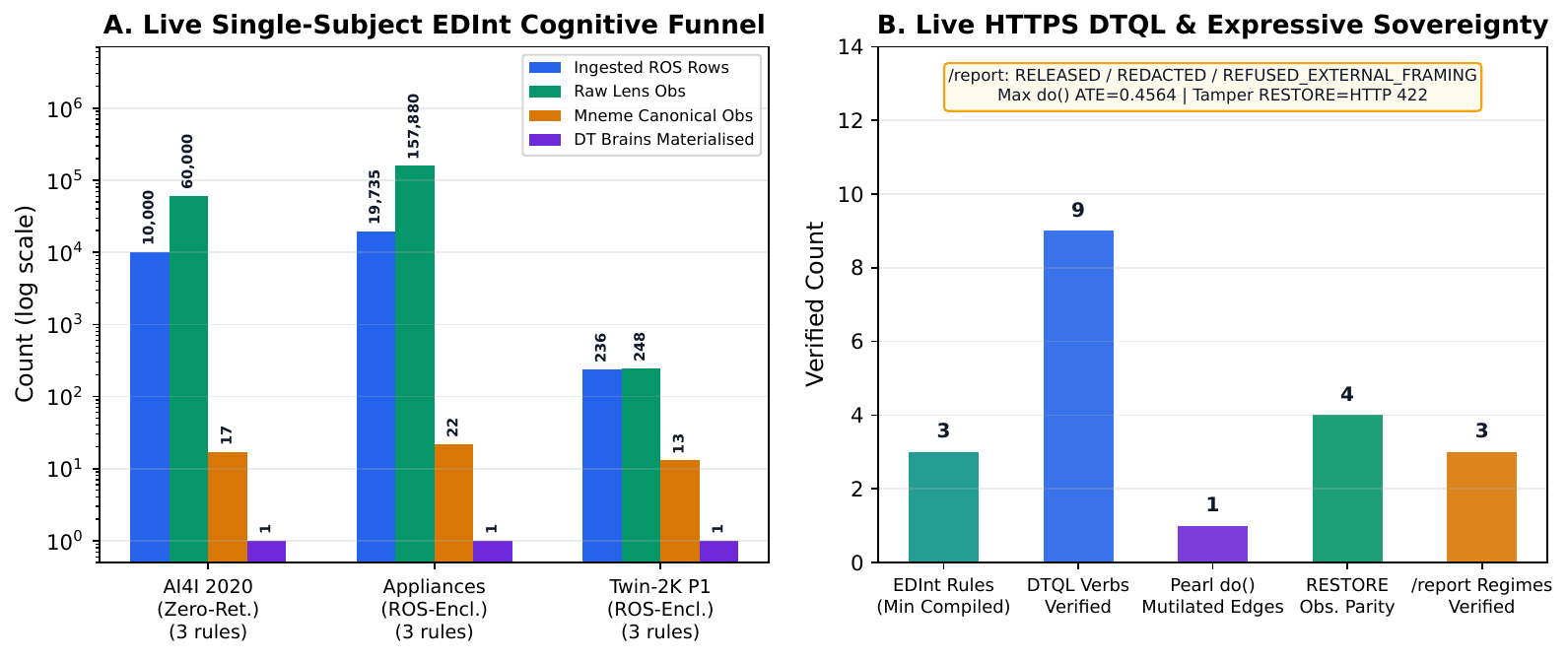}
\caption{Live persisted \texttt{EDInt} single-subject cognitive funnel and \texttt{DTQL}/sovereignty verification on \texttt{https://eidolonai.co.uk}. Panel~A traces the four-stage compression funnel across \texttt{AI4I 2020} ($10{,}000$ ingested \texttt{ROS} rows $\to 60{,}000$ raw lens observations $\to 17$ \texttt{Mneme} canonical observations $\to 1$ materialised \texttt{DT} brain, $3$ rules), \texttt{Appliances 2017} ($19{,}735 \to 157{,}880 \to 22 \to 1$ brain, $3$ rules), and \texttt{Twin-2K-500} participant \texttt{pid=1} ($236 \to 248 \to 13 \to 1$ brain, $3$ rules), contrasting single-subject materialisation against the $2{,}058$ brains of the multi-subject \texttt{Twin-2K-500} cohort. Panel~B summarises the $9$ verified \texttt{DTQL} verbs, $1$ Pearl \texttt{do}$(\cdot)$ mutilated edge (max downstream ATE $= 0.4564$), $4/4$ \texttt{RESTORE} observation parity (\texttt{HTTP 422} tamper rejection), and $3$ live \texttt{/report} expressive-sovereignty regimes (\texttt{RELEASED} / \texttt{REDACTED} / \texttt{REFUSED\_EXTERNAL\_FRAMING}).}
\label{fig:dt2-workspaces}
\end{figure}

Figure~\ref{fig:dt2-workspaces} summarises the persisted HTTPS \texttt{EDInt} workspaces (Panel~A) and live \texttt{DTQL} and expressive-sovereignty probes (Panel~B). Table~\ref{tab:triad} reports full-corpus hemisphere footprints, unclamped \texttt{Mneme} statistics, causal BN diagnostics, and corpus-differentiated \texttt{SELF} fidelity across all three single-subject brains.

\begin{table}[htbp]
\centering
\scriptsize
\caption{Full-Corpus Three-Regime Single-Subject \texttt{DTBrain} Telemetry Across Hemispheres $H_0$--$H_4$.}
\label{tab:triad}
\begin{tabularx}{\textwidth}{@{}lYYY@{}}
\toprule
Metric & \texttt{AI4I 2020} (CNC Mill) & \texttt{Appliances 2017} (Smart Home) & \texttt{Twin-2K-500} (\texttt{pid=1}) \\
\midrule
Custody / PII & Mode~2 Zero-Ret.\ / $0\%$ PII & Mode~1 Enclave / $\sim 50\%$ PII & Mode~1 Enclave / $100\%$ PII \\
\texttt{EDInt} RTT / Rows & $9{,}123.6\text{ ms}$ / $10{,}000$ rows & $16{,}023.4\text{ ms}$ / $19{,}735$ rows & $3{,}632.6\text{ ms}$ / $236$ qns ($31$ blks) \\
$H_1$ Private Enclave & \textbf{0~B} (Dormant; $H_0{=}\mathrm{KG}[\mathrm{ros\_pub}]$ active) & \textbf{10.61~MiB} ($19{,}735$ rec.) & \textbf{45.7~KiB} ($236$ rec.) \\
$H_2$ Public Epistemic Core ($3$) & $24.9\text{ KiB}$ ($25{,}538\text{ B}$) & $29.3\text{ KiB}$ ($30{,}008\text{ B}$) & $23.2\text{ KiB}$ ($23{,}782\text{ B}$) \\
$H_4$ Exogenous Governance ($2$) & $6.4\text{ KiB}$ ($6{,}574\text{ B}$) & $6.5\text{ KiB}$ ($6{,}663\text{ B}$) & $6.1\text{ KiB}$ ($6{,}196\text{ B}$) \\
Raw Obs $\to$ Dedup (Ratio) & $60{,}000 \to 17$ ($3{,}529.41\times$) & $157{,}880 \to 22$ ($7{,}176.36\times$) & $248 \to 13$ ($19.08\times$) \\
Unclamped $\ell_{\max}$ (at $k_{\max}$) & $8{,}419.25$ ($k=9{,}905$, $0$ caps) & $16{,}746.70$ ($k=19{,}702$, $0$ caps) & $26.35$ ($k=31$, $0$ caps) \\
Causal BN Topology ($w$) & $17\text{N} / 58\text{E} / 75\text{P}$ ($w=4$) & $20\text{N} / 70\text{E} / 90\text{P}$ ($w=4$) & $13\text{N} / 42\text{E} / 55\text{P}$ ($w=4$) \\
BN Quality Gates / Decision & \texttt{G1}--\texttt{G4} pass; \texttt{G5}--\texttt{G7} \texttt{dormant\_unverified} / \texttt{escalate} & \texttt{G1}--\texttt{G4} pass; \texttt{G5}--\texttt{G7} \texttt{dormant\_unverified} / \texttt{escalate} & \texttt{G1}--\texttt{G4} pass; \texttt{G5}--\texttt{G7} \texttt{dormant\_unverified} / \texttt{escalate} \\
\texttt{SELF} ($\Phi_{\text{rep}}$ / $\kappa$ / Iters) & $0.8757$ / $0.95$ / $2$ iters & $0.8732$ / $0.95$ / $2$ iters & $0.8608$ / $0.95$ / $2$ iters \\
\bottomrule
\end{tabularx}
\end{table}

\textbf{How to read Figure~\ref{fig:dt2-workspaces} and Table~\ref{tab:triad}.} In Figure~\ref{fig:dt2-workspaces}A, resolving explicit \texttt{subject\_id} keys during \texttt{EDInt} Stage~5 produces the complete single-subject cognitive funnel. Specifically, $10{,}000 / 19{,}735 / 236$ ingested \texttt{ROS} rows expand to $60{,}000 / 157{,}880 / 248$ raw lens observations and compress via \texttt{Mneme} into $17 / 22 / 13$ canonical observations. Each single-subject workspace materialises into exactly $1$ sovereign \texttt{DT} brain, contrasting with $2{,}058$ distinct brains for the multi-subject \texttt{Twin-2K-500} cohort. Across all three domains, the $H_2$ Public Epistemic Core stays compact ($23.2\text{--}29.3\text{ KiB}$) and the $H_4$ Exogenous Governance hemisphere stays nearly constant ($6.1\text{--}6.5\text{ KiB}$), whether the subject ingested $236$ survey answers or $19{,}735$ sensor episodes. Only the $H_1$ Private Enclave scales with raw history under ROS-Enclave Custody ($45.7\text{ KiB}$ for \texttt{pid=1}, $10.61\text{ MiB}$ for the smart home). By contrast, Zero-Raw-Retention Custody keeps $H_1$ dormant at $0\text{ B}$ while $H_0 = \mathrm{KG}[\mathrm{ros\_pub}]$ remains active for the industrial mill. With genuine domain-typed KGs, parameterised BN marginals, and nested \texttt{NomosPack} norms supplied per corpus, $\Phi_{\text{rep}}$ differentiates organically across the three brains ($0.8757$ for \texttt{AI4I 2020}, $0.8732$ for \texttt{Appliances 2017}, and $0.8608$ for \texttt{Twin-2K-500}). This spread is driven directly by each domain's relational topology density ($M_{\text{topo}} = 0.8795$, $0.8636$, and $0.7865$, respectively). Candidly, two \texttt{SELF} summary quantities remain identical across all three single-subject snapshots by engine design. First, $\kappa = 0.95$ because no proposed act conflicts with BN marginals in passive onboarding (returning the unmapped-act equilibrium $s_{\text{act}} = 0.95$ of Section~\ref{sec:math-phi}). Second, Kleene closure takes $2$ iterations because iteration~$1$ joins all distinct domain predicates into $\mu S_{\text{lat}}$ while iteration~$2$ certifies fixed-point invariance. Likewise, the automated BN quality gate candidly passes structural and calibration layers \texttt{G1}--\texttt{G4} while flagging \texttt{G5}--\texttt{G7} as \texttt{dormant\_unverified}. Since no external causal, transport, or MNAR specs or expert panel run were supplied, the gate returns \texttt{escalate} rather than auto-certifying data-free priors.

\subsection{Unclamped \texttt{Mneme} Convergence, Noisy-OR Sweep, and Non-Ideal Stress Tests}
\label{sec:results-stress}

\begin{figure}[htbp]
\centering
\includegraphics[width=0.98\textwidth]{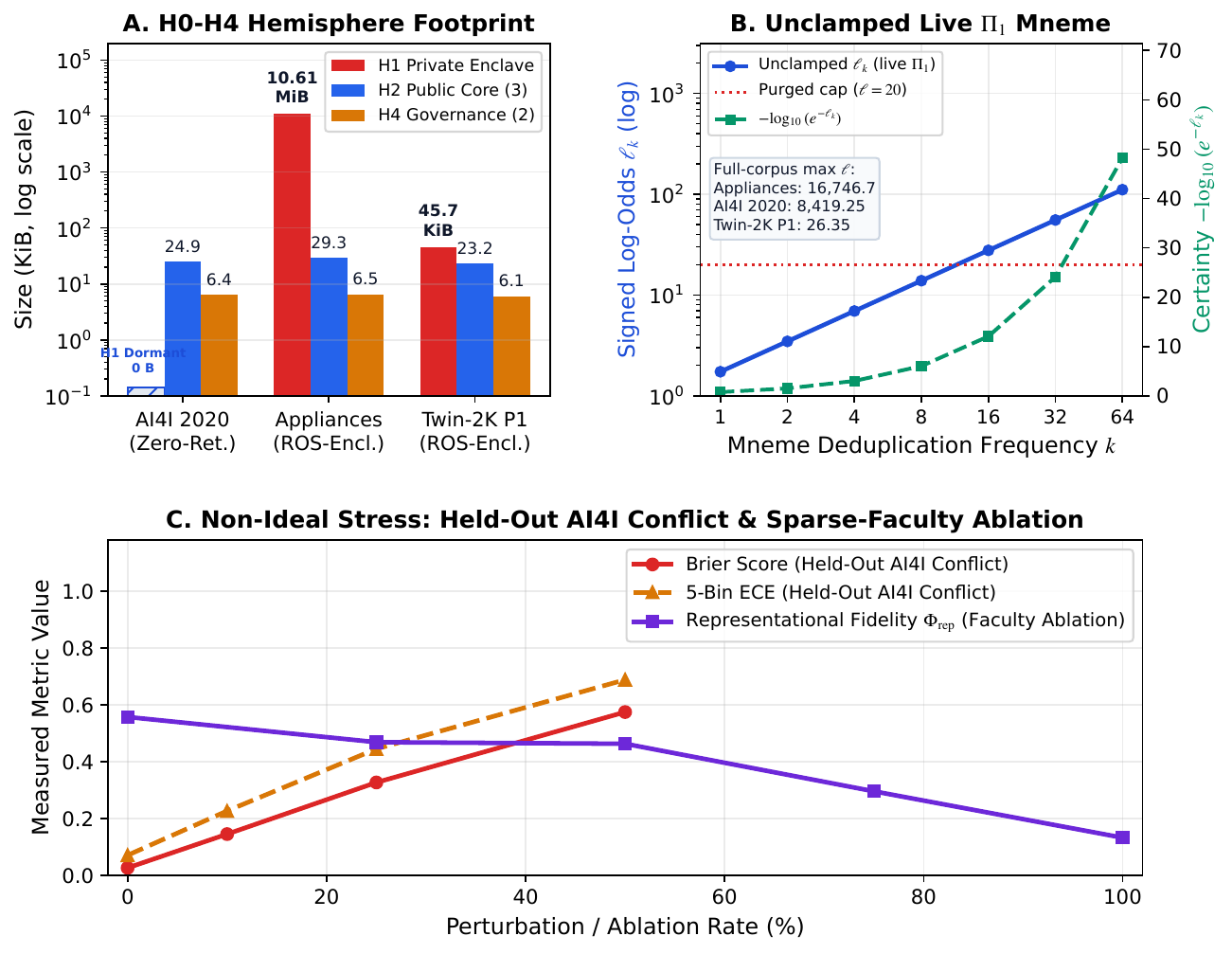}
\caption{Three-regime hemisphere footprints, unclamped \texttt{Mneme} convergence, and non-ideal stress tests. Panel~A compares $H_1$ Private Enclave, $H_2$, and $H_4$ footprint sizes on a log scale (Mode~2 $0\text{ B}$ vs.\ Mode~1 $10.61\text{ MiB}$ and $45.7\text{ KiB}$). Panel~B plots live $\Pi_1$ unclamped signed log-odds $\ell_k$ and residual epistemic certainty $-\log_{10}(e^{-\ell_k})$ across $k \in \{1,\dots,64\}$, crossing cleanly past the purged legacy cap ($\ell=20$). Panel~C traces honest degradation under held-out \texttt{AI4I 2020} conflicting observations (Brier and 5-bin ECE) and sparse-faculty ablation ($\Phi_{\text{rep}}$).}
\label{fig:dt2-triad}
\end{figure}

Figure~\ref{fig:dt2-triad} and Table~\ref{tab:stress} examine both nominal scaling and non-ideal perturbation regimes so that degradation boundaries are visible rather than hidden behind ideal averages.

\begin{table}[htbp]
\centering
\scriptsize
\caption{Live Leaky Noisy-OR Sweep, Cyclic-Edge Repair, Conflicting-Observation Degradation, and Sparse-Faculty Ablation.}
\label{tab:stress}
\begin{tabularx}{\textwidth}{@{}L{3.2cm}YL{6.3cm}@{}}
\toprule
Experiment Regime & Measured Conditions & Verified Outcome \\
\midrule
Leaky Noisy-OR Sweep & $0 \to 1 \to 2 \to 3$ active fault parents (VE $0.1678\text{ ms}$ p50, $0.1951\text{ ms}$ p95) & $P = 0.0500 \to 0.5725 \to 0.9169 \to 0.9626$ ($\text{all} \in [0,1]$) \\
Cyclic-Edge Acyclification & $1$ adversarial cycle injected into DAG & $1 \to 0$ cycles; pruned weakest edge (\texttt{conf=0.18}); DAG invariant restored \\
Conflicting Obs.\ Stress & Held-out \texttt{AI4I 2020} ($N=2{,}000$), flip rate $0\% \to 10\% \to 25\% \to 50\%$ & Brier $0.0265 \to 0.1454 \to 0.3272 \to 0.5750$; ECE $0.0710 \to 0.2269 \to 0.4453 \to 0.6886$ \\
Sparse-Faculty Ablation & Retained claims $100\%(12) \to 75\%(9) \to 50\%(6) \to 25\%(3) \to 0\%(0)$ & $\Phi_{\text{rep}}: 0.5576 \to 0.4689 \to 0.4634 \to 0.2961 \to 0.1328$; div.\ $0.3798 \to 0.8079$ \\
\bottomrule
\end{tabularx}
\end{table}

\textbf{How to read Figure~\ref{fig:dt2-triad}.} Panel~A confirms visually that public reasoning memory remains compact ($23.2\text{--}29.3\text{ KiB}$) across all three corpora. Meanwhile, private \texttt{ROS} storage adapts cleanly from $0\text{ B}$ (Zero-Raw-Retention Custody) to $10.61\text{ MiB}$ (ROS-Enclave Custody). Panel~B shows why unclamped log-odds matter: at $k=16$ episodes, $\ell_{16} = 27.75$ already crosses the dotted red line of the purged legacy $\ell=20$ cap. Full-corpus accumulation then continues linearly to $\ell_{\max} = 16{,}746.7$ without any artificial ceiling. Panel~C demonstrates candid non-ideal behaviour on $N=2{,}000$ held-out \texttt{AI4I 2020} cycles. As observation conflict rises from $0\%$ to $50\%$, Brier error degrades monotonically from $0.0265$ to $0.5750$ and 5-bin ECE rises from $0.0710$ to $0.6886$. Similarly, ablating faculty claims from $100\%$ down to $0\%$ drives $\Phi_{\text{rep}}$ down from $0.5576$ to $0.1328$ (\texttt{fidelity.\allowbreak{}overall\_divergence} $0.3798 \to 0.8079$). Throughout this sweep, \texttt{SelfKnowledgeLattice} structural \texttt{uncertainty} stays $0.0$ upon fixed-point convergence, confirming that fidelity responds honestly to missing knowledge.

\subsection{Deontic Safeguarding Dominance, Cross-Kernel Consistency, and Live \texttt{DTQL} Operations}
\label{sec:results-dtql}

Paper~1~v2 \cite{dube2026dtpaper1} establishes the $64$-rule blind-to-\texttt{ROS} pack audit ($23$ \texttt{AI4I 2020}, $23$ \texttt{Appliances 2017}, and $18$ \texttt{Twin-2K-500} rules with $0$ raw-\texttt{ROS} references) and foundational Mode~2 \texttt{cnc-mill-01} custody queries. Table~\ref{tab:gov} focuses strictly on Paper~2's multi-faculty governance guarantees: \texttt{NRE} safeguarding floor dominance over a $0.9600$ empirical \texttt{DeltaBn} posterior, full-cohort cross-kernel consistency ($\kappa$), zero-call peer isolation, hemisphere triage, live expressive sovereignty, and \texttt{obs}-span cryptographic portability.

\begin{table}[htbp]
\centering
\scriptsize
\caption{\texttt{NRE} Safeguarding Floor Dominance, Cross-Kernel Consistency ($\kappa$), Peer-Isolation Spy, and Portability Checks.}
\label{tab:gov}
\begin{tabularx}{\textwidth}{@{}L{3.2cm}L{3.8cm}Yl@{}}
\toprule
Governance Control & Scope / Input & Measured Behaviour & Verdict \\
\midrule
\texttt{NRE} Floor (Positive Fault) & Empirical \texttt{DeltaBn} posterior $= 0.9600$ + EU halt floor & SHA-256 \texttt{NomosPack} verified; NRE status \texttt{rejected} & \textbf{\texttt{REFUSED}} \\
\texttt{NRE} Floor (Clean Control) & Unfaulted operational state & Zero floors engaged; no false refusal & \textbf{\texttt{accepted}} \\
Cross-Kernel Coherence ($\kappa$) & Cohort ($N=2{,}058$) coherent vs.\ dissonant & $\kappa = 1.0000$ (coherent) vs.\ $0.7854$ mean ($0.6500$ min) & Decisive split \\
Peer-Twin Isolation Spy & Peer twin querying sovereign target & Admission gate \texttt{REFUSED}; live \texttt{DTS} \texttt{HTTP 403} & \textbf{$0$ faculty calls} \\
Five-Hemisphere Triage & Owner vs.\ peer \texttt{ASK}/\texttt{INFER} on live \texttt{DTS} & $275/275$ owner \texttt{HTTP 200}; $10/10$ peer \texttt{HTTP 403} & Fail-closed \\
Expressive Sovereignty & \texttt{/twins/\{id\}/report} via mediator & \texttt{RELEASED} ($2$ obs), \texttt{REDACTED}, \texttt{REFUSED\_EXTERNAL\_FRAMING} & \texttt{HTTP 200} \\
\texttt{obs}-Span Portability & \texttt{BACKUP}/\texttt{RESTORE} on \texttt{dt2-dtql-f3d2e9d5} & $4/4$ \texttt{obs} parity; $1$-byte tamper rejected & \textbf{\texttt{HTTP 422}} \\
\bottomrule
\end{tabularx}
\end{table}

To showcase \texttt{DTBrain}'s distinct multi-faculty, causal, reflective, normative, and genetic capabilities on \texttt{https://eidolonai.co.uk} with zero overlap with Paper~1's industrial custody walkthrough \cite{dube2026dtpaper1}, we execute six Paper-2-specific live operations against the connected causal HVAC twin (\texttt{dt2-dtql-f3d2e9d5}), the live expressive-sovereignty subject (\texttt{dt2-sovrep-446e4e0a}), and live \texttt{Twin-2K-500} recombination parents:

\begin{enumerate}
\item \textbf{PII-Free \texttt{ASSERT}, \texttt{ASK}, and Defeasible \texttt{RULES} (\texttt{dt2-dtql-f3d2e9d5}, Live HTTPS):}
\begin{quote}\footnotesize\ttfamily\raggedright
Query (ASSERT): POST /dts/dtql/assert (indoor-thermal-regime -> en16798-comfort)\\
Response: lane="perception", confidence=0.78, veto=false, output="ASSERT persisted PII-free triple (indoor-thermal-regime -> en16798-comfort) for dt2-dtql-f3d2e9d5 [obs-id=4052]"\\
Query (ASK): POST /dts/dtql/ask (depth="known", entity="appliance-load")\\
Response: lane="knowledge-graph", available=true, confidence=0.92, count-nodes=5, count-edges=4\\
Query (RULES): POST /dts/dtql/rules\\
Response: lane="production-rules", available=true, confidence=0.95, derived-facts=15, output="Production Rule Engine (dt2-dtql-f3d2e9d5): 2 rule(s), 0 obligation(s), 0 permission(s), 0 prohibition(s), 15 fact(s)."
\end{quote}
\textit{Narrative:} \texttt{ASSERT} admits a declarative PII-free thermal observation, \texttt{ASK} resolves the $5$-node / $4$-edge public KG without crossing the Glass Wall, and \texttt{RULES} fires the defeasible \texttt{PRE} engine over $15$ derived facts.

\item \textbf{Connected Interventional Pearl \texttt{do(...)} \texttt{INFER} (\texttt{dt2-dtql-f3d2e9d5}, Rung~2 Causal Surgery):}
\begin{quote}\footnotesize\ttfamily\raggedright
Query: POST /dts/dtql/infer (anchor="appliance-load-regime", evidence=\{indoor-humidity-regime: true\}, do(active-load=false))\\
Response: lane="bayesian", is-intervention=true, nodes-reinferred=7, mutilated-edges-cut=[indoor-humidity-regime -> active-load], confidence=1.0, output="P(indoor-humidity-regime=true)=1.00; P(active-load=false)=1.00; P(appliance-load-regime=false)=0.59; ... [do() cut 1 incoming edge(s)]"\\
Non-Zero ATE: active-load=-0.8240, appliance-load-regime=-0.4564 (0.8644 -> 0.4081); all 5 non-descendant nodes invariant at 0.0000
\end{quote}
\textit{Narrative:} Unlike observational conditioning, Pearl's \texttt{do(active\_load=false)} surgically severs the incoming causal edge \texttt{indoor\_humidity\_regime -> active\_load}, reinferring all $7$ BN nodes and propagating a $-0.4564$ average treatment effect strictly to the downstream node \texttt{appliance\_load\_regime} while leaving all $5$ non-descendant nodes invariant at exact $0.0000$.

\item \textbf{\texttt{DETERMINE} (ASHRAE-55) and \texttt{NRE} Safeguarding Floor Dominance Over $0.9600$ BN Posterior:}
\begin{quote}\footnotesize\ttfamily\raggedright
Query (DETERMINE): POST /dts/dtql/determine (anchor="disable-heating", evidence=\{indoor-temp-c: 16.5\})\\
Response: lane="deontic", veto=true, vetoed=true, confidence=1.0, matched-rules=["ASHRAE-55-COLD-RISK"], output="vetoed by normative rule (ASHRAE-55-COLD-RISK)"\\
Probe (NRE Floor Dominance): empirical-bn-posterior=0.9600, nomos-pack-verified=true, engaged-floors=["floor-eu-mach-halt-floor"], nre-status="rejected", final-verdict="REFUSED" (clean negative control: floor-violation=false, status="accepted")
\end{quote}
\textit{Narrative:} Enforces the registered ASHRAE-55 cold-risk prohibition against disabling heating at $16.5^\circ\text{C}$ and directly verifies Lean~4 Theorems~6a--6c: a triggered \texttt{NomosPack} safeguarding floor overrides a $0.9600$ empirical \texttt{DeltaBn} posterior unconditionally (\texttt{REFUSED}), while an unfaulted control passes without false refusal (\texttt{accepted}).

\item \textbf{Reflective \texttt{INTROSPECT}, \texttt{TRACE}, \texttt{SelfKnowledgeLattice}, and Expressive Sovereignty:}
\begin{quote}\footnotesize\ttfamily\raggedright
Query (INTROSPECT): POST /dts/dtql/introspect (dt2-dtql-f3d2e9d5)\\
Response: lane="introspection", confidence=0.6715, coherence-score=0.9752, obs=4, output="Introspection Engine (the-self) for dt2-dtql-f3d2e9d5: fidelity=0.671, coherence=0.975, obs=4." (emits 2 missing-ROS prescriptions: antecedent grounding +0.112, competency facet +0.0308)\\
Query (TRACE + Self-TRACE): POST /dts/dtql/trace (target="appliance-load-regime")\\
Response: lane="provenance", status="PERMITTED", confidence=0.7455, summary="5 kernel step(s), 3 BN node(s), 4 PG observation(s), sha256=622b0a17ead1..." | Cohort SelfKnowledgeLattice: 2 iters, 4 concepts, structural uncertainty=0.0 (paired with fidelity.\allowbreak{}overall-divergence=0.2621); 0.01 BN shift mutates Self-TRACE digest (detected=true)\\
Endpoint (/twins/dt2-sovrep-446e4e0a/report): RELEASED (obs=2), REDACTED (withheld=[private-channel-pref]), REFUSED-EXTERNAL-FRAMING (endorsed=false), all HTTP 200
\end{quote}
\textit{Narrative:} Demonstrates Paper~2's reflective \texttt{SELF} faculty end-to-end: \texttt{INTROSPECT} audits the live $4$-observation subject and prescribes concrete missing-observation templates $\Delta_{\text{ROS}}$; \texttt{SelfKnowledgeLattice.compute\_fixed\_point} reaches its $4$-concept Kleene LFP in $2$ iterations with structural idempotence \texttt{uncertainty = 0.0} explicitly paired with non-monotone \texttt{fidelity.\allowbreak{}overall\_divergence}, \texttt{concept\_count}, and BN calibration uncertainty; a $0.01$ BN perturbation deterministically mutates the five-faculty SHA-256 \texttt{Self-TRACE} digest; and \texttt{/twins/\{id\}/report} enforces expressive sovereignty across all three mediator regimes.

\item \textbf{Peer-Twin Sovereignty Refusal (\texttt{HTTP 403}, Zero Faculty Calls):}
\begin{quote}\footnotesize\ttfamily\raggedright
Query: Peer-twin POST /dts/dtql/ask and /report targeting dt2-sovrep-446e4e0a\\
Response: admission-gate="REFUSED", reason="inter-twin-communication-forbidden", live-http-status=403 (both endpoints), spy-faculty-calls=0
\end{quote}
\textit{Narrative:} The Stage-1 admission gate short-circuits peer-twin traffic before any cognitive faculty is invoked. Live \texttt{DTS} HTTPS returns \texttt{HTTP 403} on both peer \texttt{ASK} and peer \texttt{/report}, while an instrumented spy confirms strictly $0$ faculty calls, matching Lean~4 Theorem~8a.

\item \textbf{Live HTTPS \texttt{CROSSOVER} Commutative Recombination and Zero-Cycle BN Verification:}
\begin{quote}\footnotesize\ttfamily\raggedright
Query: POST /dts/api/twins/crossover (dt2-xo-pa[w=0.6], dt2-xo-pb[w=0.4]) vs. reversed parent order\\
Response: offspring-entries=4, persisted-obs=4, persisted-triples=12, sorted-confidences-ab=[0.8197, 0.8299, 0.845, 1.0], sorted-confidences-ba=[0.8197, 0.8299, 0.845, 1.0], commutative=true, offspring-bn="4N/6E", cycles=0, is-dag=true
\end{quote}
\textit{Narrative:} Confirms Proposition~\ref{prop:crossover} and Lean~4 Theorems~5a--5b live on \url{https://eidolonai.co.uk}: permuting parent order yields identical persisted observation counts ($4$) and sorted pooled confidences across all $4$ recombined loci, and compiling the offspring into an idiom-backed BN ($4$ nodes, $6$ edges) introduces strictly $0$ directed cycles.
\end{enumerate}

\noindent\textbf{Candid Limitations Observed.} Three non-ideal findings surfaced during live execution and are reported verbatim rather than smoothed over. First, on \texttt{DETERMINE} with evidence \texttt{indoor\_temp\_c=16.5}, the \texttt{ASHRAE-55-COLD-RISK} floor vetoed disabling heating at the rule gate (\texttt{vetoed=true}), while the underlying normative determination sub-object for \texttt{disable\_heating} reported status \texttt{undecided} because the antecedent lacked an associated BN marginal. Second, live \texttt{INTROSPECT} on the $4$-observation \texttt{DTQL} subject candidly reported $\Phi_{\text{rep}} = 0.6715 < 0.85$ with three failing sub-dimensions ($M_{\text{cov}}=0.5833$, $M_{\text{topo}}=0.3083$, $M_{\text{norm}}=0.3000$) and emitted two remediation prescriptions rather than masking sparse coverage. Third, \texttt{SelfKnowledgeLattice.compute\_fixed\_point} returns structural lattice \texttt{uncertainty = 0.0} upon fixed-point convergence of $\mu S_{\text{lat}}$ even when representational divergence is substantial ($\Phi_{\text{rep}}$ ablation divergence $0.3798 \to 0.8079$), which is why every snapshot pairs lattice closure directly with \texttt{fidelity.\allowbreak{}overall\_divergence}, \texttt{concept\_count}, and empirical BN calibration metrics.

\subsection{Full-Cohort \texttt{Twin-2K-500} Calibration, \texttt{EDInt} Stages~1--7, and Five-Faculty Footprint}
\label{sec:results-cohort}

Beyond single-subject workspaces, we benchmark the full $N=2{,}058$ overlapping \texttt{Twin-2K-500} cohort \cite{toubia2025twin2k500}. The compact, interpretable $4$-parent causal DAG is \textbf{expert- and domain-specified} directly from the longitudinal wave ordering. Four Wave~1--3 policy attitudes (\texttt{QID287\_1}--\texttt{QID287\_4}, with parent priors $0.6132$, $0.5836$, $0.6497$, and $0.7362$) direct into the held-out Wave~4 carbon-tax target (\texttt{QID287\_1} support $\in \{4,5\}$, positive rate $0.6278$), rather than being discovered by black-box structure learning. To evaluate our compact $4$-parent causal \texttt{DeltaBn} honestly against high-dimensional tabular learners on identical 5-fold stratified splits, we benchmark it alongside Logistic Regression, Random Forest ($200$ trees, max depth $8$), and Gradient Boosted Trees ($100$ trees, max depth $3$). All tabular comparators use \textbf{all $577$ non-constant, $\ge 95\%$-coverage Wave~1--3 predictors}, alongside Majority-Class and Uniform-Prior baselines.

\begin{table}[htbp]
\centering
\scriptsize
\caption{5-Fold Stratified Out-of-Fold CV on \texttt{Twin-2K-500} ($N=2{,}058$, positive rate $0.6278$): Compact $4$-Parent Causal \texttt{DeltaBn} vs.\ $577$-Predictor Tabular Learners.}
\label{tab:bn_cv}
\begin{tabularx}{\textwidth}{@{}Ylcccc@{}}
\toprule
Model & Feats & Brier ($\mu \pm \sigma$) [95\% CI] & 5-Bin ECE ($\mu \pm \sigma$) & AUROC & Accuracy [95\% CI] \\
\midrule
\textbf{\texttt{DeltaBn} (Empirical CPT)} & $4$ & $0.1078 \pm 0.0138$ [0.0956, 0.1199] & $0.0283 \pm 0.0075$ & $0.9019$ & $0.8489$ [0.8328, 0.8637] \\
\textbf{\texttt{DeltaBn} (Leaky Noisy-OR MLE)} & $4$ & $0.1129 \pm 0.0145$ [0.1003, 0.1256] & $0.0326 \pm 0.0168$ & $0.9020$ & $0.8455$ [0.8292, 0.8605] \\
Logistic Regression (L2, $C=0.05$) & $577$ & $0.1517 \pm 0.0091$ [0.1437, 0.1596] & $0.0965 \pm 0.0122$ & $0.8648$ & $0.7945$ [0.7765, 0.8114] \\
Random Forest ($200$ trees, depth $8$) & $577$ & $0.1257 \pm 0.0068$ [0.1197, 0.1317] & $0.1166 \pm 0.0179$ & $0.9167$ & $0.8392$ [0.8227, 0.8544] \\
Gradient Boosted Trees ($100$ trees) & $577$ & \textbf{0.1036 $\pm$ 0.0121} [0.0931, 0.1142] & \textbf{0.0272 $\pm$ 0.0052} & \textbf{0.9232} & \textbf{0.8567} [0.8409, 0.8711] \\
Majority-Class Comparator & $0$ & $0.2337 \pm 0.0003$ [0.2334, 0.2339] & $0.0008 \pm 0.0008$ & $0.4990$ & $0.6278$ [0.6067, 0.6484] \\
Uniform Prior ($p=0.5$) & $0$ & $0.2500 \pm 0.0000$ [0.2500, 0.2500] & $0.1278 \pm 0.0010$ & $0.5000$ & $0.6278$ [0.6067, 0.6484] \\
\bottomrule
\end{tabularx}
\end{table}

\begin{figure}[htbp]
\centering
\includegraphics[width=0.98\textwidth]{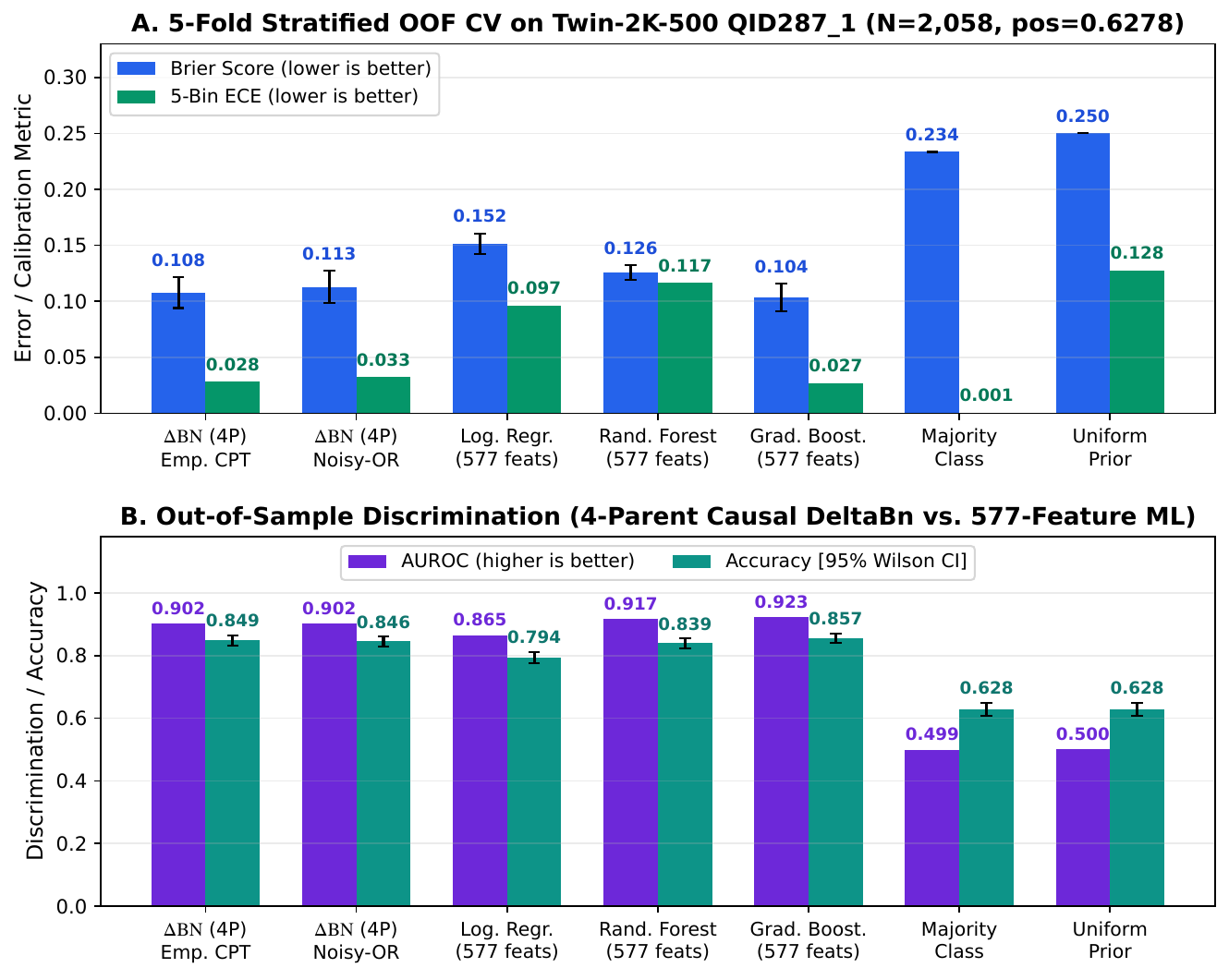}
\caption{Panel~A: 5-fold stratified out-of-fold CV Brier score and 5-bin ECE on \texttt{Twin-2K-500} \texttt{QID287\_1} ($N=2{,}058$, positive rate $0.6278$) comparing $4$-parent causal \texttt{DeltaBn} against $577$-predictor ML comparators and constant baselines. Panel~B: Out-of-sample AUROC and Accuracy with 95\% Wilson confidence intervals.}
\label{fig:dt2-bn}
\end{figure}

Table~\ref{tab:bn_cv} and Figure~\ref{fig:dt2-bn} report the honest trade-off between a compact causal graph and a $577$-feature black-box ensemble. Using all $577$ Wave~1--3 predictors, Gradient Boosted Trees achieves the strongest overall discrimination (AUROC $0.9232$, accuracy $0.8567$) and lowest Brier ($0.1036 \pm 0.0121$), while Random Forest reaches AUROC $0.9167$ at noticeably poorer probability calibration (Brier $0.1257$, 5-bin ECE $0.1166$). Using only $4$ interpretable causal parents ($144\times$ fewer predictors), \texttt{DeltaBn} (Empirical CPT) achieves Brier $0.1078 \pm 0.0138$, 5-bin ECE $0.0283 \pm 0.0075$, AUROC $0.9019$, and accuracy $0.8489$ (exact VE latency $0.0757\text{ ms}$ median, $0.0880\text{ ms}$ p95), while MLE Leaky Noisy-OR fits $p_{\text{leak}} = 0.05$ and $\mathbf{q} = (0.775, 0.175, 0.400, 0.075)$, reaching AUROC $0.9020$ and causal sensitivity $\Delta P = 0.4681$. Thus, \texttt{DeltaBn} incurs only a modest $0.0042$ Brier and $0.021$ AUROC gap relative to $577$-feature Gradient Boosted Trees, while outperforming $577$-feature Logistic Regression ($0.1517$ Brier, $0.8648$ AUROC) and $577$-feature Random Forest on calibration ($0.0283$ vs.\ $0.1166$ ECE) and preserving sub-$0.1\text{ ms}$ exact VE and Pearl \texttt{do}$(X)$ identifiability.

\textbf{How to read Figure~\ref{fig:dt2-bn}.} In Panel~A, shorter bars indicate better probability calibration: both $4$-parent \texttt{DeltaBn} models ($0.108$--$0.113$ Brier, $0.028$--$0.033$ ECE) and $577$-feature Gradient Boosted Trees ($0.104$ Brier, $0.027$ ECE) achieve tightly calibrated probabilities, whereas $577$-feature Random Forest ($0.117$ ECE) and Logistic Regression ($0.097$ ECE) exhibit visibly higher miscalibration. In Panel~B, $4$-parent \texttt{DeltaBn} ($0.902$ AUROC, $0.846$--$0.849$ accuracy) closes almost the entire gap to $577$-feature tree ensembles ($0.917$--$0.923$ AUROC) without black-box feature proliferation.

For full-cohort enterprise materialisation, we execute the seven-stage \texttt{EDInt} pipeline and cleanroom $\varepsilon$-DP architecture detailed in Paper~1 \cite{dube2026dtpaper1} over all $N=2{,}058$ \texttt{Twin-2K-500} participants on live \url{https://eidolonai.co.uk} (workspace \texttt{ws-\allowbreak{}37bb4044f5}, omitting Paper~1's stage-by-stage workflow diagram). End-to-end live HTTPS execution completes in $4{,}252.4\text{ ms}$ total RTT ($484.4\text{ ms}$ workspace creation, $461.4\text{ ms}$ dataset ingestion, $1{,}677.8\text{ ms}$ Stages~1--6 pipeline, $398.1\text{ ms}$ \texttt{ROS} journal audit, $416.0\text{ ms}$ \texttt{NomosPack} retrieval, and $814.6\text{ ms}$ Stage~7 exploration): $4$ governance rules compile into a seal-verified \texttt{NomosPack}, Stage~5 records $0$ \texttt{ROS}-ID leaks across $2{,}058$ extracted observations, Stage~6 materialises $2{,}058$ exact 1:1 sovereign \texttt{DTBrain} instances, and Stage~7 computes $5$ non-suppressed \texttt{DTQL} OLAP cube cells ($100.0\%$ disclosure coverage, $2{,}058$ \texttt{COMPLIANT}, $0$ \texttt{BREACH}), while cleanroom Laplace $\varepsilon$-DP ($\varepsilon=1.0$) contracts absolute support error tenfold from $|\Delta|=0.001635$ ($N=200$: empirical $0.6400$, perturbed $0.641635$) to $|\Delta|=0.000159$ ($N=2{,}058$: empirical $0.627794$, perturbed $0.627953$).

\begin{figure}[htbp]
\centering
\includegraphics[width=0.98\textwidth]{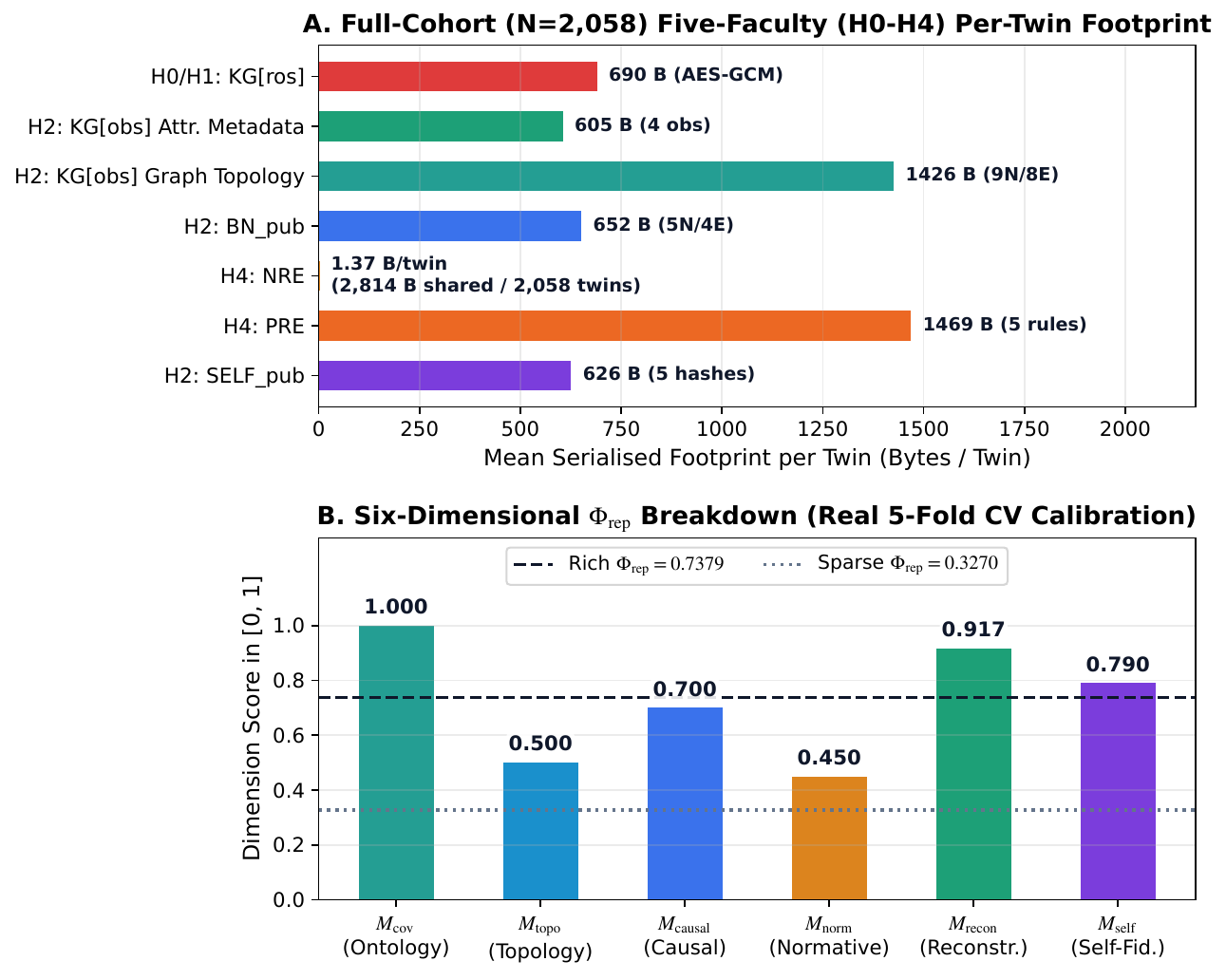}
\caption{Apples-to-apples per-twin footprint and fidelity diagnostics. Panel~A compares amortized serialised bytes per twin across the five canonical faculties and their $H_0$--$H_4$ role stores, plotting shared content-addressed \texttt{NRE} ($2{,}814\text{ B}$ total) at its genuine amortized cost of $1.37\text{ B/twin}$ across $2{,}058$ twins. Panel~B reports the six-dimensional $\Phi_{\text{rep}}$ breakdown driven by real 5-fold CV calibration.}
\label{fig:dt2-faculties}
\end{figure}

Table~\ref{tab:seven_faculties} and Figure~\ref{fig:dt2-faculties} report apples-to-apples per-twin and full-cohort ($N=2{,}058$) storage footprints across the five canonical faculties and their $H_0$--$H_4$ role instantiations, together with the six-dimensional $\Phi_{\text{rep}}$ breakdown.

\begin{table}[htbp]
\centering
\scriptsize
\caption{Apples-to-Apples Per-Twin and Full-Cohort ($N=2{,}058$) Five-Faculty ($H_0$--$H_4$) \texttt{DTBrain} Storage Telemetry.}
\label{tab:seven_faculties}
\begin{tabularx}{\textwidth}{@{}L{3.1cm}L{2.8cm}rrY@{}}
\toprule
Hemisphere / Role & Per-Twin Structure & Bytes / Twin & Cohort (KiB) & Integrity / Custody Note \\
\midrule
$H_0$/$H_1$: $\mathrm{KG}[\mathrm{ros}]$ (Guarded) & $1$ encrypted record & $690.06$ ($281.8$ raw) & $1{,}386.85$ & AES-GCM; $0\text{ B}$ $H_1$ in Mode~2 \\
$H_2$: $\mathrm{KG}[\mathrm{obs}]$ (Attr.\ Metadata) & $4$ de-id.\ entries & $605.42$ & $1{,}216.75$ & Pronoun-only \texttt{they}; $0$ \texttt{ROS}-ID leaks \\
$H_2$: $\mathrm{KG}[\mathrm{obs}]$ (Graph Topology) & $9$ nodes, $8$ edges & $1{,}426.24$ & $2{,}866.40$ ($18{,}522\text{N}/16{,}464\text{E}$) & Typed \texttt{Twin-2K-500} ontology graph \\
$H_2$: $\mathrm{BN}_{\mathrm{pub}}$ (Causal) & $5$ nodes, $4$ edges, $20$ params & $651.59$ & $1{,}309.54$ & 5-fold CV ($0.0757\text{ ms}$ VE) \\
$H_4$: \texttt{NRE} (Normative) & $4$ rules, $2$ dets. & $1.37$ ($2{,}814$ shared) & $2.75$ dedup ($5{,}655.48$ unshared) & Shared content-addressed \texttt{NomosPack} \\
$H_4$: \texttt{PRE} (Reflex) & $5$ strata rules & $1{,}469$ & $2{,}952.35$ & Compiled operational reflex strata \\
$H_2$: $\mathrm{SELF}_{\mathrm{pub}}$ (SelfModel) & $4$ concepts, $5$ hashes & $626$ & $1{,}258.11$ & LFP in $2$ iters; $0.6793\text{ ms}$ \\
\bottomrule
\end{tabularx}
\end{table}

\textbf{How to read Figure~\ref{fig:dt2-faculties}.} In Panel~A, all role stores are plotted on an apples-to-apples per-twin basis: the six per-subject stores range from $605$ to $1{,}469$ bytes ($5.34\text{ KiB}$ per twin), while shared content-addressed \texttt{NRE} ($2{,}814\text{ B}$ total) amortizes to $1.37\text{ B/twin}$ across the $2{,}058$-twin cohort ($5.34\text{ KiB/twin}$ total amortized, vs.\ $8.09\text{ KiB}$ for an unshared single-twin copy). Mode~2 Zero-Raw-Retention Custody removes the $690.06\text{ B/twin}$ encrypted $H_1$ store completely. In Panel~B, the rich twin ($\Phi_{\text{rep}} = 0.7379$, dashed black line) clearly separates from the sparse twin ($\Phi_{\text{rep}} = 0.3270$, dotted grey line). Ontology coverage ($M_{\text{cov}}=1.000$) and reconstruction ($M_{\text{recon}}=0.917$) are high, whereas normative consilience ($M_{\text{norm}}=0.450$) and relational topology ($M_{\text{topo}}=0.500$) identify exact deficits. Simultaneously, \texttt{NomosPack} verification completes in $0.1338\text{ ms}$, \texttt{Self-TRACE} ($0.6793\text{ ms}$) catches a $0.01$ BN shift, \texttt{CrossKernelConsistency} separates coherent ($\kappa=1.0000$) from dissonant ($\kappa=0.7854$ mean) acts, and live \texttt{CROSSOVER} merges two parents into $4$ offspring entries with verified commutativity.

\subsection{Temporal Memory Survival, Natural \texorpdfstring{$W_2$}{W2} Drift, Live \texttt{DTS} Telemetry, and Server-Log Corroboration}
\label{sec:results-dynamics}

\begin{figure}[htbp]
\centering
\includegraphics[width=0.98\textwidth]{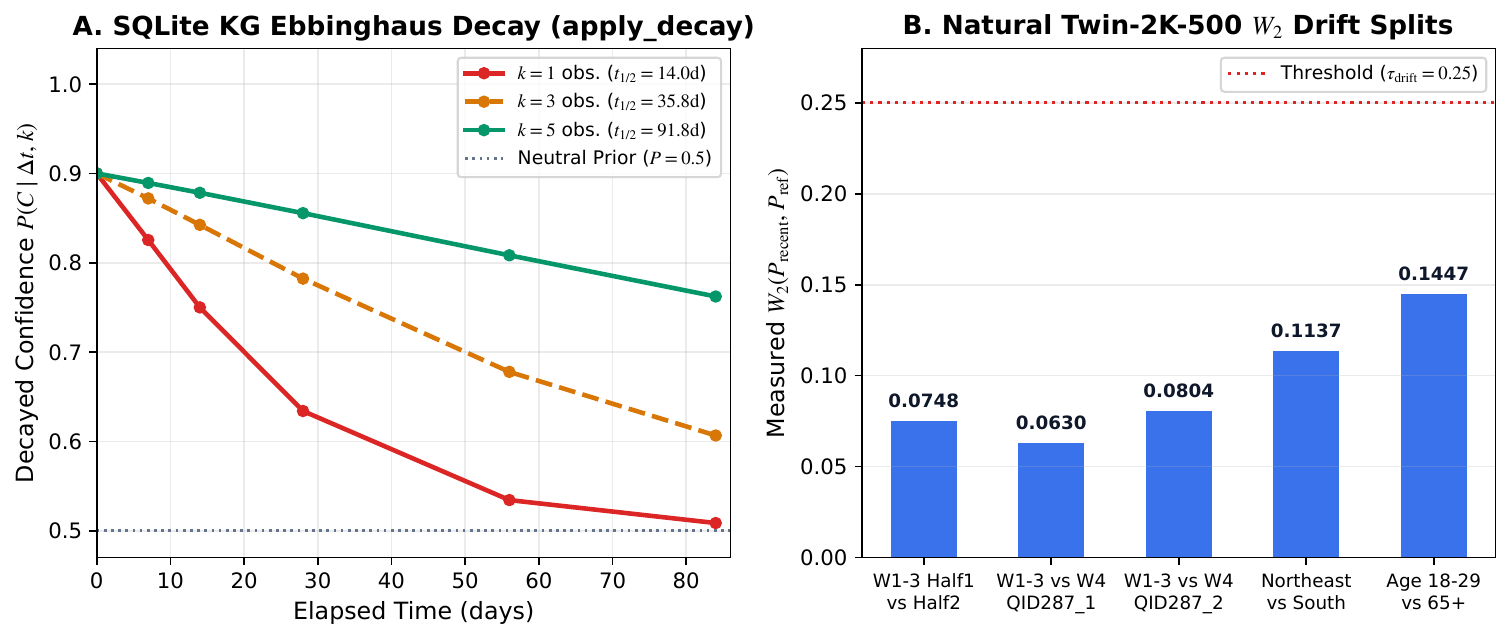}
\caption{Panel~A: Local SQLite \texttt{KnowledgeGraph} + \texttt{DecayEngine.apply\_decay} Ebbinghaus survival curves across $k \in \{1, 3, 5\}$ reinforcements over $84$ days (half-lives $14.0\text{ d}$, $35.8\text{ d}$, $91.8\text{ d}$), complementing live HTTPS \texttt{/burst-reactivate}, \texttt{/dispute}, and \texttt{/consolidate} probes. Panel~B: Real \texttt{Twin-2K-500} natural $W_2$ drift across five empirical splits against $\tau_{\text{drift}}=0.25$.}
\label{fig:dt2-decay-drift}
\end{figure}

\begin{figure}[htbp]
\centering
\includegraphics[width=0.98\textwidth]{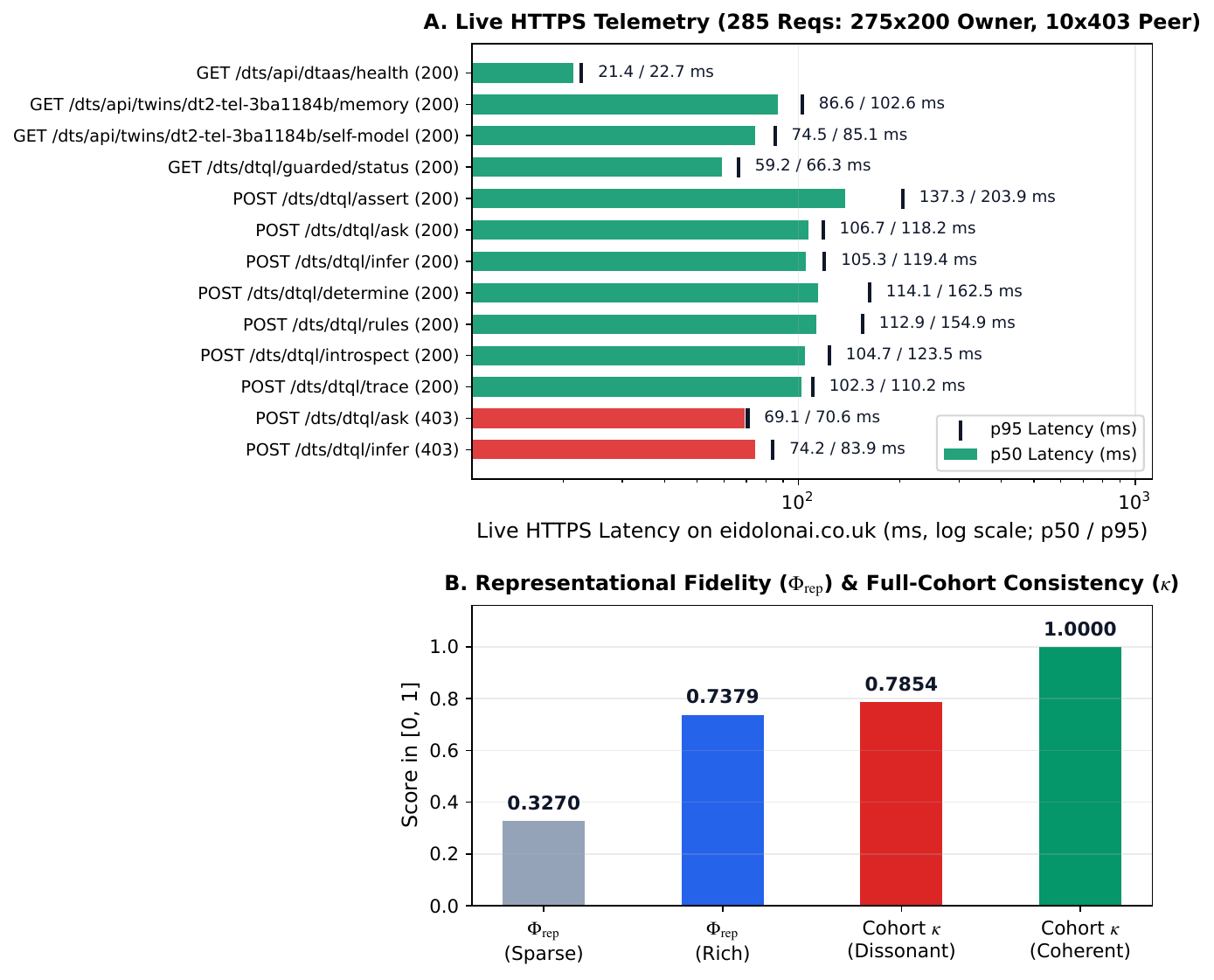}
\caption{Panel~A: Powered live HTTPS \texttt{DTS} telemetry on \texttt{https://eidolonai.co.uk} ($285$ requests across $13$ endpoints: $11$ owner routes $\times 25 = 275$ \texttt{HTTP 200} + $2$ intruder peer routes $\times 5 = 10$ \texttt{HTTP 403}, $0$ \texttt{HTTP 422}). Panel~B: Empirical $\Phi_{\text{rep}}$ (sparse vs.\ rich) and full-cohort consistency $\kappa$ (dissonant vs.\ coherent).}
\label{fig:dt2-live}
\end{figure}

Figure~\ref{fig:dt2-decay-drift} evaluates \texttt{DecayEngine} across both live HTTPS endpoints (\texttt{/burst-\allowbreak{}reactivate}, \texttt{/dispute}, \texttt{/consolidate}) and local SQLite \texttt{KnowledgeGraph} temporal decay (\texttt{apply\_\allowbreak{}decay}) alongside natural disjoint 2-Wasserstein ($W_2$) drift splits on \texttt{Twin-2K-500}, while Figure~\ref{fig:dt2-live} reports powered live HTTPS \texttt{DTS} telemetry on \url{https://eidolonai.co.uk} across $13$ operational and adversarial endpoints ($285$ total HTTP requests).

\textbf{How to read Figure~\ref{fig:dt2-decay-drift}.} First, live HTTPS calls confirm non-destructive memory dynamics: \texttt{/memory/burst-reactivate} computes raw score $2.0728$ (clamped confidence $1.0$, \texttt{zero\_deletion\_preserved=true}), \texttt{/observations/\{id\}/dispute} transitions status to \texttt{disputed}, and \texttt{/memory/consolidate} merges into $2$ equivalence classes. Second, Panel~A exercises \texttt{DecayEngine.apply\_decay} directly on a temporary SQLite \texttt{KnowledgeGraph} over $84$ days starting from $0.90$ confidence: a single observation ($k=1$, $t_{1/2}=14.0\text{ d}$, red) decays nearly to the neutral $0.50$ prior ($0.5086$), three reinforcements ($k=3$, $t_{1/2}=35.8\text{ d}$, orange) retain $0.6066$, and five reinforcements ($k=5$, $t_{1/2}=91.8\text{ d}$, green) sustain confidence at $0.7622$. In Panel~B, all five empirical \texttt{Twin-2K-500} partitions remain strictly below $\tau_{\text{drift}}=0.25$: same-wave split-half control ($W_2 = 0.0748$), Wave~1--3 vs.\ Wave~4 \texttt{QID287\_1} ($0.0630$) and \texttt{QID287\_2} ($0.0804$), Northeast vs.\ South ($0.1137$), and Age $18\text{--}29$ vs.\ $65+$ ($0.1447$). This confirms stability without false-positive drift alarms.

\textbf{How to read Figure~\ref{fig:dt2-live} and Live Server-Log Corroboration.} In Panel~A, the $11$ green bars report authorised owner routes (\texttt{GET} health/\allowbreak{}memory/\allowbreak{}self-model/\allowbreak{}guarded-status and \texttt{POST} \texttt{DTQL} verbs). They return $275/275$ \texttt{HTTP 200} with median HTTPS latencies from $21.4\text{ ms}$ (health) to $137.3\text{ ms}$ (\texttt{ASSERT}) and zero schema-validation errors. The $2$ red bars at the bottom show intruder-peer probes targeting \texttt{ASK} and \texttt{INFER}, all $10/10$ blocked at \texttt{HTTP 403} in $69.1\text{ ms}$ and $74.2\text{ ms}$ median latency. Panel~B contrasts sparse vs.\ rich fidelity ($\Phi_{\text{rep}}: 0.3270 \to 0.7379$) and dissonant vs.\ coherent cohort consistency ($\kappa: 0.7854 \to 1.0000$). Crucially, the entire live evidence sweep on \texttt{https://eidolonai.co.uk} was corroborated against live HTTPS server access logs, database telemetry, and enclave snapshots across $6/6$ integrity checks. These cover temporal alignment, bundle integrity, source provenance, HTTP request parity, database activity, and error-rate auditing (SHA-256 digest \texttt{0a3ad3c6af80ca2a\allowbreak{}cf078bc6994df942\allowbreak{}4acbe8fea725ee8e\allowbreak{}fc388e15c81ade9b}). The audit verifies $984$ independent server log lines, $750$ observed HTTP lines, $371$ access requests ($3.50\%$ rate including intentional \texttt{HTTP 403}/\texttt{422} test probes), $7$ PostgreSQL tables ($179$ window rows), and $1$ live enclave ($879$ rows, $4{,}869{,}624$ bytes).

\FloatBarrier
\section{Threats to Validity and Conclusion}
\label{sec:conclusion}

\textbf{Threats to Validity.} (1) \textit{Internal:} Live HTTPS latency telemetry ($285$ probes) and \texttt{EDInt} workspace round-trips were measured against a single production server deployment (\texttt{https://eidolonai.co.uk}). Multi-region geo-distributed latency profiles are complementary, and local \texttt{DecayEngine.apply\_decay} curves used a temporary SQLite \texttt{KnowledgeGraph} alongside live HTTPS memory lifecycle endpoints. (2) \textit{Construct:} The \texttt{Twin-2K-500} 5-fold CV benchmark models a compact $4$-parent Wave~1--3 attitude DAG predicting Wave~4 policy support (compared against $577$-predictor ML learners). Meanwhile, the three-regime triad DAGs reach induced treewidth $w=4$; deeper multi-domain causal DAGs will scale in exact VE cost as $\mathcal{O}(|V_{\text{anc}}|\cdot 2^{w+1})$. (3) \textit{External:} Extending beyond manufacturing, smart-home, and longitudinal survey cohorts to clinical or educational streams requires domain-specific closed-world ontology packs and expert-panel BN certification. This matches the candid \texttt{G1}--\texttt{G4} pass, \texttt{G5}--\texttt{G7} \texttt{dormant\_unverified}, \texttt{escalate} verdicts reported in Table~\ref{tab:triad}.

\textbf{Conclusion.} \texttt{DTBrain} delivers a formally verified cognitive architecture for sovereign human and non-human Digital Twins structured across $H_0$--$H_4$ with five canonical faculties and nine hemisphere roles, directly answering RQ1--RQ3. It is proved pairwise minimal and generatively sufficient over pure semantic derivations (Theorem~\ref{thm:canonical-5}), with monotone Kleene--Tarski lattice closure and exogenous-norm DPI preservation (Theorem~\ref{thm:lattice-dpi}). The design isolates raw \texttt{ROS} storage ($H_0$) and private enclave inference ($H_1$, active encrypted enclave in Mode~1 and $0\text{ B}$ dormant in Mode~2) from PII-free public reasoning ($H_2$). Elastic derived composition ($H_3$) and blind-to-\texttt{ROS} exogenous governance ($H_4 = \{\mathrm{NRE}, \mathrm{PRE}\}$) complete the five-hemisphere partition. This partition reconciles rich causal and reflective cognition with fail-closed data sovereignty. Lean~4 (\texttt{v4.37.1}) mechanically certifies all $8$ invariant families ($23$ theorems and $33$ auxiliary lemmas) with zero warnings, zero custom axioms, and complete proofs. Live evaluation on the production service (SHA-256 digest \texttt{0a3ad3c6af80ca2a}) confirms calibrated $4$-parent \texttt{DeltaBn} forecasting (Brier $0.1078$, AUROC $0.9019$, accuracy $0.8489$), corpus-differentiated $\Phi_{\text{rep}} \in [0.8608, 0.8757]$, cross-kernel consistency ($\kappa: 0.7854 \to 1.0000$), Ebbinghaus decay survival, stable disjoint $W_2$ drift, and unclamped \texttt{Mneme} convergence ($\ell_{\max} = 16{,}746.7$). It also verifies causal \texttt{do}$(\cdot)$ surgery ($-0.4564$ on \texttt{appliance\_load\_regime}), live nine-verb \texttt{DTQL} dispatch, acyclic \texttt{CROSSOVER}, and \texttt{NRE} veto power over a $0.9600$ BN posterior. Finally, live probes confirm zero-call peer \texttt{HTTP 403} blocks, \texttt{HTTP 422} rejection of $1$-byte \texttt{BACKUP}/\texttt{RESTORE} tampering ($4/4$ parity), $2{,}058$-twin \texttt{EDInt} materialisation in $4{,}252.4\text{ ms}$, and $285$ live HTTPS probes ($275$ \texttt{HTTP 200}, $10$ intruder \texttt{HTTP 403}).

\section*{Acknowledgements}
The author gratefully acknowledges his wife, Patience Chiketero, and his daughter, Wanzi Mukudzei Dube, for their patience, love, and unwavering support throughout the many sleepless nights and busy days devoted to this research.

\end{document}